\pdfoutput=1
\documentclass[letterpaper]{article} 
\usepackage{aaai2027}  
\nocopyright 
\usepackage[hyphens]{url}  
\usepackage{graphicx} 
\usepackage{amsmath,amssymb}
\usepackage{pifont}
\usepackage{natbib}  
\usepackage{caption} 
\usepackage{subcaption}
\usepackage{algorithm}
\usepackage{algpseudocode} 
\usepackage{tabularx}
\providecommand{\cmark}{\ding{51}}
\providecommand{\xmark}{\ding{55}}

\usepackage{newfloat}
\usepackage{listings}
\DeclareCaptionStyle{ruled}{labelfont=normalfont,labelsep=colon,strut=off} 
\floatstyle{ruled}
\newfloat{listing}{tb}{lst}{}
\floatname{listing}{Listing}

\usepackage{booktabs}
\usepackage{multirow}
\usepackage{colortbl}
\usepackage{booktabs,multirow,graphicx}
\usepackage[table]{xcolor}

\title{$C^2$: Content-Aware Token Compression for Efficient Video LLMs}
\author{
    Joonsik Nam\textsuperscript{\rm 1},
    Hyunbin Kim\textsuperscript{\rm 1},
    Hyunwoo Yu\textsuperscript{\rm 1},
    Kyeongbo Kong\textsuperscript{\rm 2}\corresponding,
    Suk-Ju Kang\textsuperscript{\rm 1}\corresponding
}
\affiliations{
    \textsuperscript{\rm 1}Sogang University\\
    \textsuperscript{\rm 2}Pusan National University\\
    js.nam@sogang.ac.kr, hbkim.r@gmail.com, hyunwoo137@naver.com, kbkong@pusan.ac.kr, sjkang@sogang.ac.kr
}

\usepackage{xspace}
\providecommand{\method}{\ensuremath{{C}^{2}}\xspace}

\begin{document}
\pdfinfo{
/TemplateVersion (2027.2)
}
\maketitle

\begin{abstract}
Video Large Language Models (Video LLMs) have demonstrated remarkable capabilities in video understanding, while processing large visual-token sequences can require substantial computation and memory.
Existing video token compression methods often exploit temporal redundancy by partitioning videos into shared frame-level segments and compressing each independently.
However, since shared boundaries can split persistent content into segment-specific candidates, post-hoc selection may retain multiple tokens for the same content or lose evidence from unselected fragments.
To address this issue, we propose Content-aware Token Compression ($C^2$), a novel training-free token compression framework that consolidates cross-boundary observations into content-specific temporal structures.
$C^2$ selects complementary anchors within each frame, associates them across frames through bidirectional confidence, and globally selects the resulting structures.
Experiments across diverse Video LLM architectures, benchmarks, and token budgets show that $C^2$ consistently achieves competitive performance.
On Qwen2.5-VL, $C^2$ retains only 2.5\% and 5\% of the visual tokens while maintaining 89.3\% and 92.8\% of the original performance, respectively.
In our end-to-end efficiency evaluation, $C^2$ achieves Time-to-First-Token (TTFT) comparable to compression methods with the lowest peak GPU memory among them.
\end{abstract}

\begin{figure*}[t]
\centering
\includegraphics[width=\textwidth]{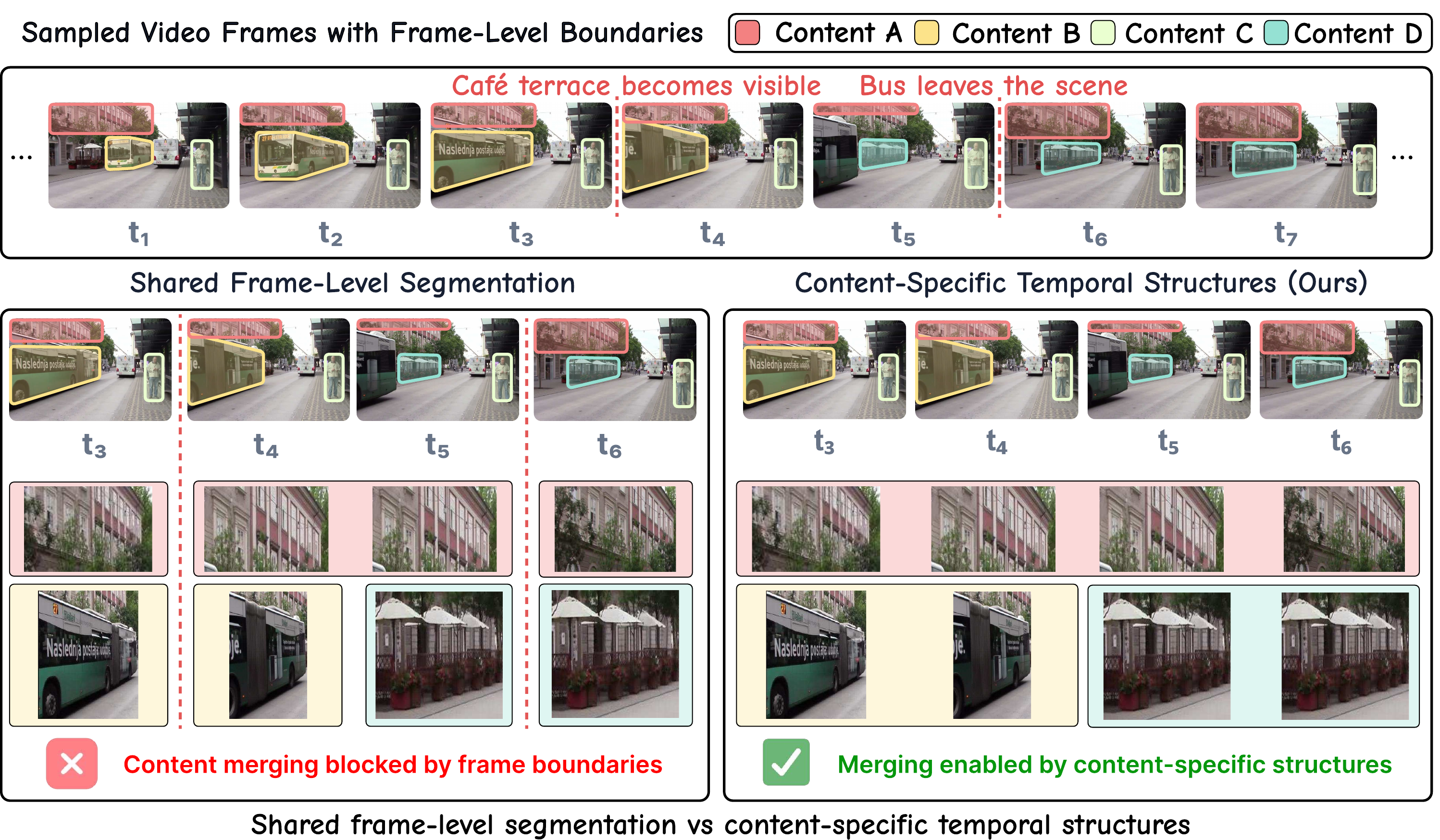}
\caption{Motivation of \method.  Shared frame-level boundaries can fragment persistent content and prevent cross-segment consolidation, whereas \method constructs temporal structures that follow each content's temporal support. }
\label{fig:figure_1}
\end{figure*}
\section{Introduction}

Video Large Language Models (Video LLMs)~\cite{videollava,llavaonevision,llavavideo,qwen25vl,qwen3vl} have demonstrated remarkable capabilities in video understanding tasks that often require broad temporal coverage, including video question answering, temporal reasoning, and long-video comprehension.
While increasing the number of input frames can improve performance, it also increases the visual token count, leading to higher prefill latency and memory consumption.
To mitigate these costs, prior work has explored two complementary directions.
Optimized attention implementations~\cite{flashattention,flashattention2} accelerate attention computation over long sequences, whereas video token compression directly shortens the visual sequence.

To reduce spatial redundancy within individual frames, existing visual token compression methods prune less informative tokens or merge redundant ones using signals such as attention scores~\cite{fastv}, feature similarity~\cite{visionzip}, and token diversity~\cite{divprune}.
However, methods relying on explicit attention maps may require additional materialization or recomputation, offsetting part of the efficiency gains provided by optimized attention implementations.
This motivates token compression that remains compatible with optimized attention implementations.

Videos, however, contain redundancy not only within individual frames but also along the temporal axis, as similar visual content often persists across adjacent frames.
To exploit this redundancy, video-specific compression methods~\cite{flashvid,unicomp} typically organize sampled frames into temporal segments and compress the tokens independently within each segment.
Some methods~\cite{fastvid} place boundaries at salient changes between adjacent frame-level representations, whereas others~\cite{holitom} search for a boundary sequence that maximizes removable temporal redundancy.
Although these approaches effectively exploit temporal redundancy, they define boundaries at the granularity of entire frames and apply the same temporal partition to all visual tokens.

In real-world videos, different objects and regions persist for different durations.
As illustrated in Fig.~\ref{fig:figure_1}, segment-based methods impose shared frame-level boundaries on all visual tokens, so a change in one region can split content that remains persistent in another.
Although post-hoc selection can filter similar outputs across segments, it operates on candidates already formed through independent segment-wise compression.
Persistent content split by a boundary is therefore represented by multiple segment-specific candidates.
Retaining all segment-specific candidates for the same visual content consumes more of the token budget, whereas selecting only a subset may omit evidence from the unselected fragments.
This boundary-induced fragmentation highlights the need to consolidate persistent evidence across segments before global selection.

We therefore propose the Content-aware Token Compression (\method), a novel training-free framework that organizes visual evidence into content-specific temporal structures.
Rather than imposing shared frame-level segments, \method associates repeated observations of the same visual content across frames, allowing each temporal structure to adapt to how its evidence evolves and persists over time.
First, \method selects a compact set of visual anchors within each frame according to their marginal contribution to feature-space coverage.
Next, bidirectional confidence scoring identifies strongly supported anchor associations between adjacent frames and  transitively groups them into content-specific temporal structures.
Finally, \method globally selects structures according to their accumulated coverage and feature complementarity.
Token compression through this content-specific organization reduces redundant representation and yields broader visual coverage.


Our main contributions are summarized as follows:
\begin{itemize}
    \item
    We identify a structural limitation of shared frame-level temporal organization, which applies the same temporal boundaries to objects and regions with different dynamics.

    \item
    We propose \method, a training-free framework that extracts representative content, connects recurring observations bidirectionally, and globally selects complementary temporal structures.
    It operates before the LLM and remains compatible with optimized attention implementations.

    \item
    Across diverse Video LLMs and token budgets, \method achieves competitive performance and a $1.9\times$ TTFT speedup over full-token inference, with TTFT comparable to competing methods and the lowest peak GPU memory among them.
\end{itemize}

\begin{figure*}[t]
\centering
\includegraphics[width=\textwidth,height=0.4\textheight]{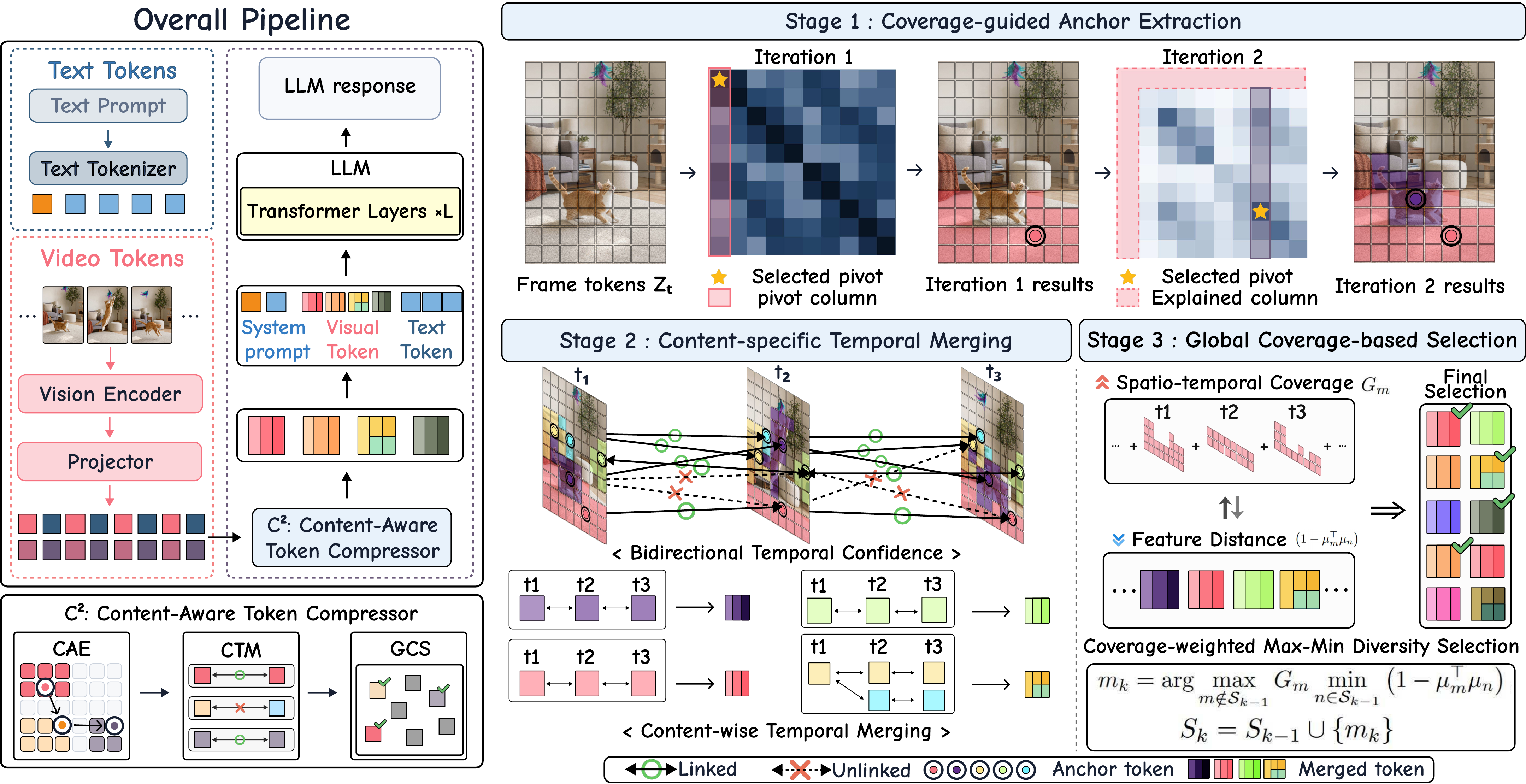}
\caption{Overview of \method, a three-stage framework that organizes temporal redundancy according to individual content dynamics.
Coverage-guided Anchor Extraction (CAE) identifies complementary content anchors within each frame.
Content-specific Temporal Merging (CTM) associates anchors across adjacent frames and consolidates recurring observations into content-specific temporal structures.
Global Coverage-based Selection (GCS) selects high-coverage and diverse structures to form the final compressed visual sequence.}
\label{fig:method_figure}
\end{figure*}
\section{Related Work}

\subsection{Video Large Language Models}

Video LLMs typically encode sampled frames as ordered visual-token sequences~\cite{videollava,longvila}.
LLaVA-OneVision~\cite{llavaonevision} spatially downsamples frame features, whereas LLaVA-Video~\cite{llavavideo} uses SlowFast-style token allocation to balance spatial detail and temporal coverage; the retained tokens are then processed by the LLM in temporal order.
Qwen2.5-VL~\cite{qwen25vl} further introduces dynamic-FPS sampling and absolute-time-aligned position encoding, while Qwen3-VL~\cite{qwen3vl} improves timestamp alignment and temporal grounding.
Explicit temporal localization is also studied in time-aware Video LLMs~\cite{timechat,timesuite}.
Other approaches aggregate or resample cross-frame information~\cite{videochatgpt,videollama,chatunivi,longvu}, or construct compact frame representations before LLM processing~\cite{llamavid,slowfastllava}.
Even with these reductions, broader temporal coverage often increases the visual-token workload, motivating training-free inference-time compression.

\subsection{Efficient Inference for Video LLMs}

Efficient Video LLM inference broadly follows backend-level and token-level optimization.
Backend methods improve attention execution and memory usage without shortening the input sequence~\cite{flashattention,flashattention2,flashinfer}, whereas token methods reduce the processed sequence through pruning or merging~\cite{tome}.
General visual-token compression methods select or combine tokens before or within the LLM using attention, feature similarity, diversity, or intermediate representations~\cite{fastv,pdrop,visionzip,topv,llavaprumerge,divprune,vispruner,sparsevlm}.
These methods primarily prioritize visual-token saliency or redundancy rather than how evidence should be organized across time.

For video, methods additionally differ in their organization of temporal redundancy.
Some use local matching, spatiotemporal merging, or query-guided selection across frames~\cite{prunevid,dycoke,framefusion}.
Segment- or group-based methods compress within shared temporal units~\cite{fastvid,holitom,unicomp, flashvid}; this organization is efficient but can assign common boundaries to content with different temporal dynamics.
Other methods construct hierarchical structures or perform global and adaptive allocation~\cite{unifiedstc,metom,floc}.
\method addresses boundary-induced fragmentation, where shared temporal boundaries can split persistent content across separate candidates and limit visual coverage under a fixed token budget.
\method consolidates recurring observations before selection, allowing each structure to follow its temporal support rather than inherit shared frame-level boundaries.
\section{Method}
Shared frame-level segmentation imposes temporal boundaries on visual content with different dynamics, potentially fragmenting persistent evidence and causing evidence to be retained across multiple segments. 
To address this limitation, we propose \method, a training-free token compression framework that constructs content-specific temporal structures. 
As illustrated in Fig.~\ref{fig:method_figure}, \method comprises a three-stage pipeline that operates entirely on visual token features output before LLM input, thereby preserving compatibility with optimized attention implementations.
First, Coverage-guided Anchor Extraction (CAE) establishes the content-level units needed to model distinct temporal dynamics. Next, Content-specific Temporal Merging (CTM) organizes temporal redundancy via content-specific temporal structures. Finally, Global Coverage-based Selection (GCS) selects structures to preserve broad video evidence under a fixed token budget.
\subsection{Coverage-guided Anchor Extraction (CAE)}
To obtain a compact set of anchors that captures the distinct contents of each frame, we select token features whose span explains the frame-level feature space with minimal residual. 
For a given number of anchors $k$, we formulate frame-wise anchor selection as a column subset selection problem:
\begin{equation}
\mathcal{A}_{t,k}^{\ast}
=
\arg\min_{
\substack{
\mathcal{A}\subseteq\{1,\ldots,N\}\\
|\mathcal{A}|=k
}
}
\left\|
\left(
\mathbf{I}-\mathbf{P}_{t,\mathcal{A}}
\right)
\mathbf{Z}_t^\top
\right\|_F^2,
\label{eq:cae_objective}
\end{equation}
where $\mathbf{Z}_t$ contains the $\ell_2$-normalized token features of frame $t$, and $\mathbf{P}_{t,\mathcal{A}}$ projects them onto the subspace spanned by the selected anchors.
We approximate the objective using the residual-norm pivoting criterion of column-pivoted QR. We implement this criterion via pivoted Cholesky on the token Gram matrix $\mathbf{G}_t$, selecting at each step the token with the largest diagonal entry of the residual Gram matrix. 
Each pivot therefore introduces the feature direction least covered by the current anchors, and the procedure terminates once the target coverage $\gamma$ is reached.
We define
\begin{equation}
\mathbf{G}_t
=
\mathbf{Z}_t\mathbf{Z}_t^\top,
\qquad
\mathbf{R}_t^{(0)}
=
\mathbf{G}_t,
\end{equation}
where $\mathbf{R}_t^{(k)}$ denotes the residual Gram matrix after $k$ pivots.
Let $\mathcal{A}_t^{(k)}$ denote the anchor set after $k$ pivots, initialized as $\mathcal{A}_t^{(0)}=\emptyset$.
The $k$-th pivot $p_{t,k}$ is given by
\begin{equation}
p_{t,k}
=
\arg\max_{i\notin\mathcal{A}_t^{(k-1)}}
\left[\mathbf{R}_t^{(k-1)}\right]_{ii},
\qquad
k=1,\ldots,K_t.
\label{eq:cae_pivot}
\end{equation}
To accommodate varying feature diversity across frames, CAE continues pivot selection until the normalized feature coverage
reaches the target $\gamma$, equivalently until the normalized residual energy falls below $1-\gamma$.
Formally, the stopping iteration is defined as
\begin{equation}
K_t
=
\min\left\{
k: 1-
\frac{
\operatorname{tr}\left(\mathbf{R}_t^{(k)}\right)
}{
\operatorname{tr}\left(\mathbf{G}_t\right)
}
\geq\gamma
\right\}.
\label{eq:cae_stop}
\end{equation}
After selecting $p_{t,k}$, we update the anchor set as $\mathcal{A}_t^{(k)} = \mathcal{A}_t^{(k-1)}\cup\{p_{t,k}\}$.
The diagonal residual indicates how much of the visual information represented by each token remains uncovered by the current anchors.
The selected pivot therefore serves as a complementary visual anchor for an underrepresented region of the frame.
Finally, CAE outputs the frame-wise anchor set
$\mathcal{A}_t=\{p_{t,1},\ldots,p_{t,K_t}\}$
and assigns each selected anchor $p_{t,k}$ a normalized coverage gain $g_{t,p_{t,k}}$, defined as
\begin{equation}
g_{t,p_{t,k}} =
\frac
{\operatorname{tr}\left(\mathbf{R}_t^{(k-1)}\right)-\operatorname{tr}\left(\mathbf{R}_t^{(k)}\right)}
{\operatorname{tr}\left(\mathbf{G}_t\right)-\operatorname{tr}\left(\mathbf{R}_t^{(K_t)}\right)}.
\label{eq:cae_gain}
\end{equation}
A larger $g_{t,p_{t,k}}$ indicates that anchor $p_{t,k}$ makes a greater relative contribution to the total feature coverage achieved by the $K_t$ anchors in frame $t$.
By selecting anchors according to residual feature coverage and adapting their number to each frame, CAE reduces redundant representatives while preserving diverse visual evidence for subsequent temporal structuring.

\begin{table*}[t]
\centering
\renewcommand{\arraystretch}{0.80} 
\resizebox{\textwidth}{!}{%
\begin{tabular}{lcccccccccc}
\toprule
\multirow[c]{2.5}{*}{\textbf{Method}} & \multirow[c]{1.5}{*}{\textbf{Retention}} & \multicolumn{4}{c}{\textbf{VideoMME}} & \multirow[c]{1.5}{*}{\textbf{LongVideo}} & \multirow[c]{2.5}{*}{\textbf{MVBench}} & \multirow[c]{2.5}{*}{\textbf{MLVU}} & \multicolumn{2}{c}{\textbf{Avg.}} \\
\cmidrule(lr){3-6} \cmidrule(lr){10-11}
& \textbf{Ratio} & \textbf{Overall} & \textbf{Short} & \textbf{Medium} & \textbf{Long} & \textbf{Bench} & & & \textbf{Score} & \textbf{Rel. Acc. (\%)} \\
\midrule
\rowcolor{gray!15}\multicolumn{11}{c}{{Qwen2.5-VL}} \\
\midrule
Vanilla & 100\% & {61.0} & {72.4} & {60.9} & {49.7} & {58.3} & {68.3} & {59.3} & {61.7} & {100} \\
\midrule
FastVID & \multirow[c]{5}{*}{20\%} & 56.5 & 66.1 & 55.3 & 48.2 & 57.2 & 65.6 & 57.1 & 59.1 & 95.7 \\
HoliTom & & 53.7 & 62.7 & 51.9 & 46.7 & 54.6 & 61.6 & 56.8 & 56.7 & 91.8 \\
FlashVID & & 57.2 & 67.4 & 56.0 & 48.1 & \cellcolor{green!22}\textbf{57.7} & \cellcolor{green!22}\textbf{66.5} & 58.4 & 60.0 & 97.1 \\
UniComp & & 58.2 & 68.4 & 55.0 & \cellcolor{green!22}\textbf{51.2} & 56.5 & 62.3 & 57.1 & 58.5 & 94.8 \\
$C^2$ (Ours) & & \cellcolor{green!22}\textbf{59.1} & \cellcolor{green!22}\textbf{69.9} & \cellcolor{green!22}\textbf{58.2} & 49.2 & \cellcolor{green!22}\textbf{57.7} & 65.6 & \cellcolor{green!22}\textbf{59.0} & \cellcolor{green!22}\textbf{60.4} & \cellcolor{green!22}\textbf{97.8} \\
\midrule
FastVID & \multirow[c]{5}{*}{10\%} & 54.7 & 64.1 & 52.7 & 47.4 & 55.3 & 64.0 & 55.8 & 57.5 & 93.1 \\
HoliTom & & 52.1 & 61.3 & 50.1 & 44.8 & 52.1 & 57.4 & 55.1 & 54.2 & 87.8 \\
FlashVID & & 54.7 & 65.0 & 52.8 & 46.2 & 56.6 & \cellcolor{green!22}\textbf{64.9} & \cellcolor{green!22}\textbf{57.1} & 58.3 & 94.5 \\
UniComp & & 56.4 & 67.2 & 52.2 & \cellcolor{green!22}\textbf{49.9} & 53.3 & 59.6 & 55.7 & 56.2 & 91.1 \\
$C^2$ (Ours) & & \cellcolor{green!22}\textbf{57.3} & \cellcolor{green!22}\textbf{68.7} & \cellcolor{green!22}\textbf{55.7} & 47.7 & \cellcolor{green!22}\textbf{56.9} & 64.5 & \cellcolor{green!22}\textbf{57.1} & \cellcolor{green!22}\textbf{59.0} & \cellcolor{green!22}\textbf{95.5} \\
\midrule
FastVID & \multirow[c]{5}{*}{5\%} & 51.5 & 58.9 & 50.4 & 45.1 & 52.9 & 60.7 & 53.0 & 54.5 & 88.3 \\
HoliTom & & 50.6 & 58.4 & 49.2 & 44.1 & 48.8 & 51.4 & 52.0 & 50.7 & 82.1 \\
FlashVID & & 52.4 & 61.3 & 50.0 & 45.9 & 55.0 & 63.2 & 54.6 & 56.3 & 91.2 \\
UniComp & & 54.9 & \cellcolor{green!22}\textbf{65.4} & 50.4 & \cellcolor{green!22}\textbf{48.7} & 49.7 & 56.8 & 53.3 & 53.7 & 87.0 \\
$C^2$ (Ours) & & \cellcolor{green!22}\textbf{55.2} & 65.2 & \cellcolor{green!22}\textbf{53.1} & 47.3 & \cellcolor{green!22}\textbf{55.1} & \cellcolor{green!22}\textbf{63.4} & \cellcolor{green!22}\textbf{55.3} & \cellcolor{green!22}\textbf{57.2} & \cellcolor{green!22}\textbf{92.8} \\
\midrule
FastVID & \multirow[c]{5}{*}{2.5\%} & 50.9 & 56.9 & 50.2 & 45.7 & 50.4 & 56.7 & 52.2 & 52.5 & 85.1 \\
HoliTom & & 49.4 & 54.3 & 48.7 & 45.1 & 48.8 & 52.0 & 51.2 & 50.4 & 81.6 \\
FlashVID & & 52.1 & 60.1 & 50.2 & 46.0 & 52.2 & 60.0 & 53.2 & 54.4 & 88.1 \\
UniComp & & 52.1 & 59.6 & 50.0 & \cellcolor{green!22}\textbf{46.9} & 47.4 & 53.7 & 50.0 & 50.8 & 82.3 \\
$C^2$ (Ours) & & \cellcolor{green!22}\textbf{53.3} & \cellcolor{green!22}\textbf{62.0} & \cellcolor{green!22}\textbf{51.1} & \cellcolor{green!22}\textbf{46.9} & \cellcolor{green!22}\textbf{52.3} & \cellcolor{green!22}\textbf{61.0} & \cellcolor{green!22}\textbf{53.9} & \cellcolor{green!22}\textbf{55.1} & \cellcolor{green!22}\textbf{89.3} \\
\midrule
\rowcolor{gray!15}\multicolumn{11}{c}{{Qwen3-VL}} \\
\midrule
Vanilla & 100\% & 64.1 & 77.1 & 59.9 & 55.4 & 59.3 & 68.7 & 63.2 & 63.8 & 100 \\
\midrule
FastVID & \multirow[c]{5}{*}{20\%} & 59.7 & 70.4 & 54.8 & \cellcolor{green!22}\textbf{53.8} & 56.7 & 66.3 & 59.0 & 60.4 & 94.7 \\
HoliTom & & 59.3 & 71.3 & 54.4 & 52.0 & 56.6 & 65.9 & 59.9 & 60.4 & 94.7 \\
FlashVID & & 60.4 & 73.3 & 56.1 & 51.7 & 57.1 & 66.7 & \cellcolor{green!22}\textbf{60.2} & 61.1 & 95.7 \\
UniComp & & 59.8 & 72.0 & 55.6 & 51.9 & 55.5 & 66.9 & 59.2 & 60.4 & 94.6 \\
$C^2$ (Ours) & & \cellcolor{green!22}\textbf{61.6} & \cellcolor{green!22}\textbf{74.0} & \cellcolor{green!22}\textbf{57.8} & 52.9 & \cellcolor{green!22}\textbf{58.2} & \cellcolor{green!22}\textbf{67.8} & 59.6 & \cellcolor{green!22}\textbf{61.8} & \cellcolor{green!22}\textbf{96.8} \\
\midrule
FastVID & \multirow[c]{5}{*}{5\%} & 53.2 & 60.9 & 50.6 & 48.2 & 54.3 & 60.1 & 55.8 & 55.9 & 87.5 \\
HoliTom & & 55.1 & 64.6 & 51.4 & 49.2 & 52.7 & 62.1 & 53.8 & 55.9 & 87.6 \\
FlashVID & & 55.6 & 64.3 & \cellcolor{green!22}\textbf{52.9} & 49.4 & 54.5 & 62.1 & 55.5 & 56.9 & 89.2 \\
UniComp & & 54.7 & 62.4 & 51.8 & \cellcolor{green!22}\textbf{49.9} & 50.2 & 60.5 & 54.6 & 55.0 & 86.2 \\
$C^2$ (Ours) & & \cellcolor{green!22}\textbf{56.1} & \cellcolor{green!22}\textbf{66.4} & 52.1 & 49.8 & \cellcolor{green!22}\textbf{55.0} & \cellcolor{green!22}\textbf{63.0} & \cellcolor{green!22}\textbf{56.8} & \cellcolor{green!22}\textbf{57.7} & \cellcolor{green!22}\textbf{90.4} \\
\bottomrule
\end{tabular}%
}
\caption{Video understanding results on Qwen2.5-VL and Qwen3-VL across different visual-token retention ratios. Rel. Acc. reports the average score relative to the corresponding full-token model. \protect\colorbox{green!22}{\textbf{Best}} denotes the best result within each model and retention setting.}
\label{tab:qwen2_5_vl_video_benchmark}
\end{table*}
\subsection{Content-specific Temporal Merging (CTM)}
To construct content-specific temporal structures, CTM associates the anchors extracted by CAE across adjacent frames using pairwise feature similarity.
CTM reduces ambiguity in unidirectional associations through bidirectional confidence, which combines forward and backward transition probabilities into a single confidence score.
We define the transition probability from frame $t$ to frame $t+1$ as
\begin{equation}
\mathbf{P}_{t\rightarrow t+1}
=
\operatorname{Softmax}_{j}
\left(
\frac{
\mathbf{Z}_{t,\mathcal{A}_t}
\mathbf{Z}_{t+1,\mathcal{A}_{t+1}}^{\top}
}{
\tau
}
\right), \quad \tau > 0,
\label{eq:ctm_directional}
\end{equation}
where $\tau$ is the transition sensitivity, and the softmax is applied over $j\in\mathcal{A}_{t+1}$ for each $i\in\mathcal{A}_t$.
The reverse association matrix
$\mathbf{P}_{t+1\rightarrow t}$
is defined analogously by exchanging the two frames.
We then define the bidirectional confidence matrix as
\begin{equation}
\mathbf{B}^{(t)}
=
\mathbf{P}_{t+1\rightarrow t}
\odot
\mathbf{P}_{t\rightarrow t+1}^{\top}.
\label{eq:ctm_confidence}
\end{equation}
Using the bidirectional confidence, CTM links each anchor in frame $t+1$ to its most confident predecessor in frame $t$ only when their confidence exceeds $\lambda_{\mathrm{B}}$:
\begin{equation}
i_j^\star
=
\arg\max_{i\in\mathcal{A}_t} B_{ji}^{(t)},
\qquad
B_{j i_j^\star}^{(t)}
\geq
\lambda_{\mathrm{B}}.
\label{eq:ctm_matching}
\end{equation}
Transitively linking these anchor-level correspondences across consecutive frames forms the content-specific temporal structures $\{\mathcal{C}_m\}_{m=1}^{M}$.
Each structure therefore spans a temporal support determined by its linked visual content.
For each structure, CTM consolidates its linked anchors into a single structure-level candidate.
It accumulates their coverage gains and averages the features of constituent anchors to merge temporal redundancy:
\begin{equation}
G_m
=
\sum_{(t,i)\in\mathcal{C}_m}
g_{t,i},
\qquad
{\phi}_m
=
\frac{1}{|\mathcal{C}_m|}
\sum_{(t,i)\in\mathcal{C}_m}
\mathbf{x}_{t,i},
\label{eq:ctm_merge}
\end{equation}
where $G_m$ denotes the accumulated coverage of $\mathcal{C}_m$, $\mathbf{x}_{t,i}$ denotes the pre-normalization visual
feature, and ${\phi}_m$ is its merged visual feature.
Each merged candidate inherits the position of its first occurrence, and the selected candidates are ordered by these original spatiotemporal indices.
GCS can allocate the token budget among structure-level candidates instead of fragments induced by frame-level boundaries.
\subsection{Global Coverage-based Selection (GCS)}
Given the content-specific structures formed by CTM, GCS constructs the final compressed sequence to preserve broad and complementary visual evidence under the target token budget.
GCS initializes the selected set with the structure of highest accumulated coverage and subsequently applies a coverage-weighted max-min rule:
\begin{equation}
m_k
=
\arg\max_{m\notin\mathcal{S}_{k-1}}
G_m
\min_{n\in\mathcal{S}_{k-1}}
\left(
1-{\mu}_m^\top{\mu}_n
\right),
\label{eq:gcs_selection}
\end{equation}
\begin{equation}
    \mathcal{S}_k = \mathcal{S}_{k-1} \cup \{m_k\},
\end{equation}
where $\mathcal{S}_{k-1}$ denotes the set of structures selected before the $k$-th iteration and the representative features ${\mu}_m,{\mu}_n$ are $\ell_2$-normalized $\phi_m$, $\phi_n$.
The coverage term $G_m$ prioritizes structures that represent more visual evidence, while the cosine distance promotes feature diversity by favoring candidates dissimilar to those already selected.
After each selection, GCS updates the selected set and reevaluates candidate complementarity until the target token budget is reached.
By selecting jointly from all content-specific temporal structures across the video, GCS allocates the token budget among temporally consolidated candidates, yielding a compact sequence with broad and complementary global coverage.

\section{Experiments}

\subsection{Experimental Settings}
\paragraph{Benchmarks}
We evaluate \method on four widely used video understanding benchmarks: Video-MME~\cite{fu2025video}, LongVideoBench~\cite{wu2024longvideobench}, MVBench~\cite{li2024mvbench}, and MLVU~\cite{zhou2025mlvu}. 
These benchmarks span diverse video durations, domains, and tasks, from fine-grained temporal perception to long-form video reasoning.
\paragraph{Implementation Details}
We evaluate \method on four video-language models: LLaVA-OneVision-7B, LLaVA-Video-7B, Qwen2.5-VL-7B, and Qwen3-VL-8B. 
Following the official evaluation settings, LLaVA-OneVision and LLaVA-Video uniformly sample 32 and 64 frames, producing $32 \times 196$ and $64 \times 169$ visual tokens, respectively. 
Qwen2.5-VL and Qwen3-VL process 32 uniformly sampled frames at dynamic resolution, yielding up to $(32/2) \times 2{,}048 = 32{,}768$ visual tokens per video after two-frame temporal patching.
For Qwen2.5-VL, the default preprocessing resizes frames, preserving aspect ratio, to 200,704--602,112 pixels (256--768 tokens per two-frame group), most commonly $336\times644$ and $560\times1008$ ($H\times W$).
We set the target coverage to $\gamma=0.95$, the bidirectional confidence threshold to $\lambda_{\mathrm{B}}=0.8$, and the transition sensitivity to $\tau=0.07$. 
The same hyperparameters are used for all model backbones. 
On Qwen2.5-VL at 5\% retention, varying one hyperparameter at a time ($\gamma\in[0.8,0.99]$, $\tau\in[0.01,0.2]$, $\lambda_{\mathrm{B}}\in[0.6,0.9]$) keeps the relative accuracy within 92.2--92.8\% (see the supplementary material).
All evaluations are performed on two NVIDIA GeForce RTX 4090 GPUs.

\begin{table*}[t]
\centering
\renewcommand{\arraystretch}{0.60}
\resizebox{\textwidth}{!}{%
\begin{tabular}{lcccccc|ccccc}
\toprule
\multirow[c]{2.5}{*}{\textbf{Method}} & \multirow[c]{1.5}{*}{\textbf{Retention}} & \multicolumn{5}{c|}{\textbf{LLaVA-OV-7B}} & \multicolumn{5}{c}{\textbf{LLaVA-Video-7B}} \\
\cmidrule(lr){3-7} \cmidrule(lr){8-12}
& \textbf{Ratio} & \textbf{MVB} & \textbf{VMME} & \textbf{LVB} & \textbf{MLVU} & \textbf{Rel. Acc. (\%)} & \textbf{MVB} & \textbf{VMME} & \textbf{LVB} & \textbf{MLVU} & \textbf{Rel. Acc. (\%)} \\
\midrule
Vanilla & 100\% & 58.4 & 58.6 & 56.6 & 63.1 & 100.0 & 60.9 & 63.7 & 59.2 & 66.0 & 100.0 \\
\midrule
HoliTom & \multirow[c]{5}{*}{20\%} & \cellcolor{green!22}\textbf{58.2} & 58.7 & 55.9 & 62.8 & 99.5 & \cellcolor{green!22}\textbf{60.9} & 62.1 & 57.7 & 62.0 & 97.2 \\
FastVID & & 58.1 & 57.4 & 57.2 & 61.2 & 98.8 & 60.7 & 61.1 & 57.4 & 64.4 & 97.5 \\
FlashVID & & 58.1 & 58.6 & 56.9 & \cellcolor{green!22}\textbf{63.0} & \cellcolor{green!22}\textbf{100.0} & 60.3 & 61.6 & 57.4 & 63.7 & 97.3 \\
UniComp & & 57.2 & \cellcolor{green!22}\textbf{58.8} & 57.5 & 62.9 & 99.9 & 57.4 & 60.6 & 57.8 & 64.1 & 96.0 \\
$C^2$ (Ours) & & 57.5 & 58.7 & \cellcolor{green!22}\textbf{58.1} & 62.6 & \cellcolor{green!22}\textbf{100.0} & 60.5 & \cellcolor{green!22}\textbf{63.2} & \cellcolor{green!22}\textbf{58.0} & \cellcolor{green!22}\textbf{64.7} & \cellcolor{green!22}\textbf{98.6} \\
\midrule
HoliTom & \multirow[c]{5}{*}{5\%} & 55.1 & 54.4 & 53.3 & 59.7 & 94.0 & 57.1 & 59.1 & 54.5 & 56.2 & 90.8 \\
FastVID & & 53.6 & 53.7 & 51.2 & 57.0 & 91.0 & 57.8 & 58.1 & 53.5 & 57.7 & 90.9 \\
FlashVID & & 54.2 & 52.1 & 52.7 & \cellcolor{green!22}\textbf{59.8} & 92.4 & 57.3 & 56.8 & 53.1 & 57.0 & 89.8 \\
UniComp & & 54.2 & 54.2 & 52.9 & 59.3 & 93.2 & 55.1 & 57.4 & 54.4 & 59.6 & 90.7 \\
$C^2$ (Ours) & & \cellcolor{green!22}\textbf{56.0} & \cellcolor{green!22}\textbf{54.5} & \cellcolor{green!22}\textbf{54.2} & 59.3 & \cellcolor{green!22}\textbf{94.6} & \cellcolor{green!22}\textbf{58.1} & \cellcolor{green!22}\textbf{59.7} & \cellcolor{green!22}\textbf{55.9} & \cellcolor{green!22}\textbf{59.8} & \cellcolor{green!22}\textbf{93.5} \\
\bottomrule
\end{tabular}%
}
\caption{Cross-backbone method comparison across different visual-token retention ratios. Rel. Acc. reports performance relative to the full-token model. \protect\colorbox{green!22}{\textbf{Best}} denotes the best result within each model and retention setting.}
\label{tab:llava_video_benchmark}
\vspace{0.8em}
\renewcommand{\arraystretch}{0.80}
\resizebox{\textwidth}{!}{%
\begin{tabular}{lcccccccccc}
\toprule
\multirow[c]{2.5}{*}{\textbf{Method}} & \multirow[c]{2.5}{*}{\textbf{\# Frames}} & \multirow[c]{1.5}{*}{\textbf{Retention}} & \multicolumn{4}{c}{\textbf{VideoMME}} & \multirow[c]{1.5}{*}{\textbf{LongVideo}} & \multirow[c]{2.5}{*}{\textbf{MLVU}} & \multicolumn{2}{c}{\textbf{Avg.}} \\
\cmidrule(lr){4-7} \cmidrule(lr){10-11}
& & \textbf{Ratio} & \textbf{Overall} & \textbf{Short} & \textbf{Medium} & \textbf{Long} & \textbf{Bench} & & \textbf{Score} & \textbf{Rel. Acc. (\%)} \\
\midrule
Vanilla & 16(x1) & 100\% & 57.3 & 66.9 & 56.0 & 49.1 & 55.8 & 56.6 & 56.6 & 100.0 \\
\midrule
HoliTom & \multirow[c]{4}{*}{80(x5)} & \multirow[c]{4}{*}{20\%} & \cellcolor{green!22}\textbf{61.6} & 72.3 & 60.2 & \cellcolor{green!22}\textbf{52.3} & 57.5 & \cellcolor{green!22}\textbf{62.2} & \cellcolor{green!22}\textbf{60.4} & \cellcolor{green!22}\textbf{106.7} \\
FlashVID & & & 59.3 & 69.7 & 57.8 & 50.3 & \cellcolor{green!22}\textbf{58.0} & \cellcolor{green!22}\textbf{62.2} & 59.9 & 105.8 \\
UniComp & & & 61.2 & 71.4 & \cellcolor{green!22}\textbf{60.3} & 51.9 & 57.3 & 62.1 & 60.2 & 106.4 \\
$C^2$ (Ours) & & & 61.5 & \cellcolor{green!22}\textbf{72.4} & \cellcolor{green!22}\textbf{60.3} & 51.7 & 57.9 & 61.5 & 60.3 & 106.5 \\
\midrule
HoliTom & \multirow[c]{4}{*}{320(x20)} & \multirow[c]{4}{*}{5\%} & 61.1 & 69.2 & \cellcolor{green!22}\textbf{61.6} & 52.7 & 57.4 & 64.4 & 61.0 & 107.8 \\
FlashVID & & & 58.1 & 67.2 & 57.8 & 49.4 & 57.5 & 63.2 & 59.6 & 105.3 \\
UniComp & & & 60.3 & 70.0 & 57.9 & 53.1 & 54.5 & 61.8 & 58.9 & 104.1 \\
$C^2$ (Ours) & & & \cellcolor{green!22}\textbf{62.1} & \cellcolor{green!22}\textbf{70.9} & 60.7 & \cellcolor{green!22}\textbf{54.7} & \cellcolor{green!22}\textbf{58.7} & \cellcolor{green!22}\textbf{64.6} & \cellcolor{green!22}\textbf{61.8} & \cellcolor{green!22}\textbf{109.2} \\
\bottomrule
\end{tabular}%
}
\caption{Video understanding results under a fixed LLM-input visual token budget on Qwen2.5-VL. \protect\colorbox{green!22}{\textbf{Best}} denotes the best result within each setting. Rel. Acc. reports performance relative
to the full-token model.}
\label{tab:fixed_budget_benchmark}

\end{table*}

\paragraph{Compared Baselines}
We compare \method with four state-of-the-art training-free Video LLM acceleration methods. 
FastVID~\cite{fastvid} combines dynamic temporal segmentation with density-based spatiotemporal pruning. 
HoliTom~\cite{holitom} jointly performs global redundancy-aware outer-LLM spatiotemporal merging and similarity-based inner-LLM token merging. FlashVID~\cite{flashvid} selects representative tokens based on attention and feature diversity before applying tree-based spatiotemporal token merging. 
UniComp~\cite{unicomp} compresses visual tokens according to information uniqueness through semantic frame grouping, adaptive token allocation, and dynamic spatial compression. 

\subsection{Main Results}
Throughout this section, the retention ratio denotes the proportion of visual tokens retained immediately before LLM processing relative to the original visual-token count.
Since MVBench consists of short video clips averaging 16 seconds, we exclude it from the fixed-budget experiments.
\paragraph{Comparison with State-of-the-Art Methods}
As shown in Tab.~\ref{tab:qwen2_5_vl_video_benchmark}, \method achieves the highest relative accuracy at every evaluated retention ratio on Qwen2.5-VL, degrading gracefully as the visual-token budget becomes increasingly constrained. At the extreme 2.5\% retention ratio, methods based on shared frame-level segmentation must select among numerous boundary-fragmented candidates using very few token slots. Even in this setting, \method retains 89.3\% of the vanilla performance and achieves the best result in every reported category, since consolidating recurring observations before global selection lets the limited budget preserve broader and more complementary visual evidence.

\paragraph{Comparison with Diverse Video LLMs}
As shown in Tab.~\ref{tab:llava_video_benchmark}, \method preserves the full-token performance on LLaVA-OneVision at 20\% retention and achieves the highest relative accuracy at 5\%. On LLaVA-Video, which uses a different frame count and visual pipeline, \method achieves the highest relative accuracy at both ratios, and its margin over the next-best method widens as retention decreases. On Qwen3-VL (Tab.~\ref{tab:qwen2_5_vl_video_benchmark}), it likewise achieves the highest relative accuracy at both 20\% and 5\% retention. These consistent results suggest that \method remains broadly effective, especially under aggressive compression.

\begin{figure}[t]
\centering
\includegraphics[width=\columnwidth]{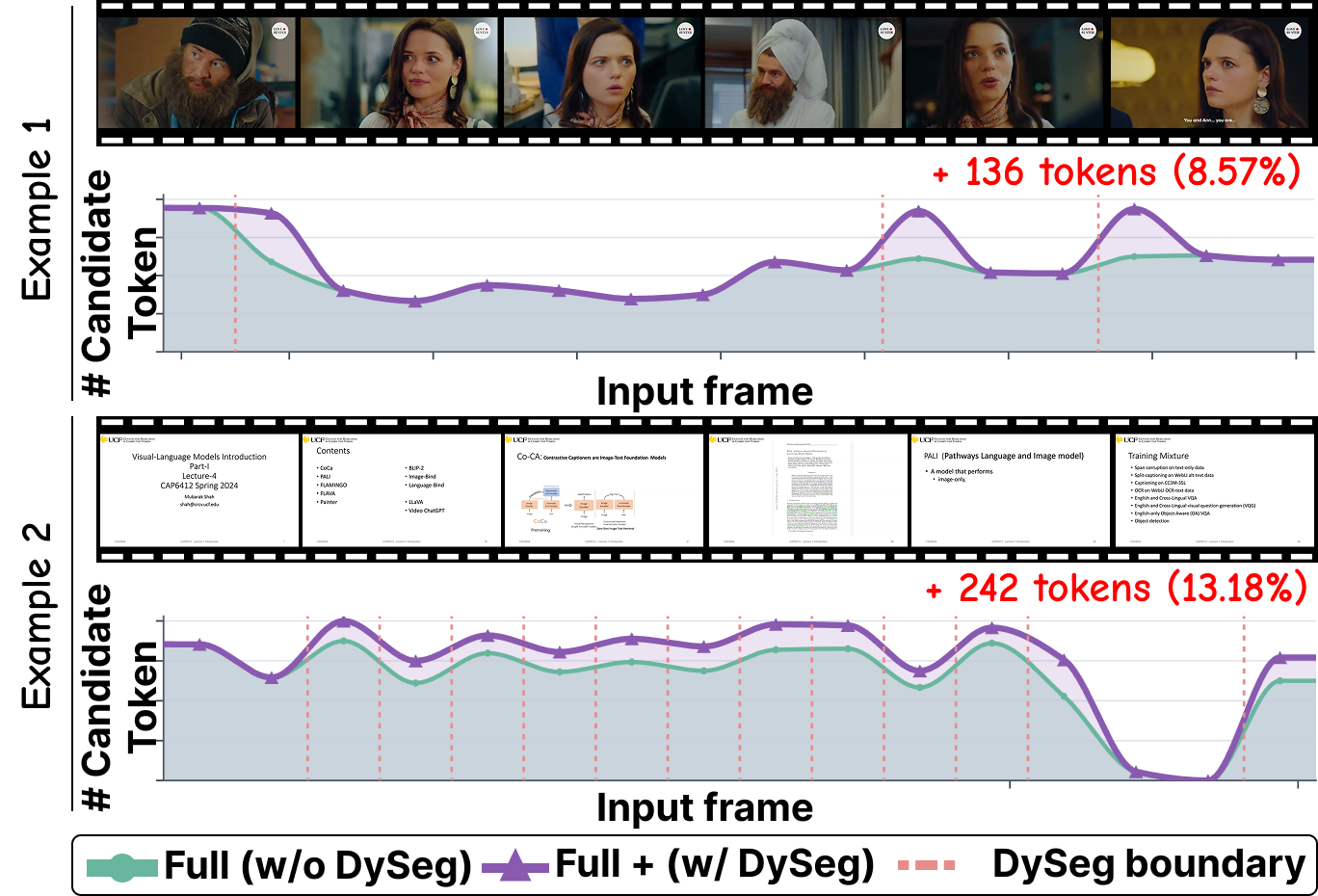}
\caption{Effect of shared frame-level segmentation on a representative example. GCS candidate-token counts per frame for \method with and without DySeg at a 5\% retention ratio.}
\label{fig:qualitative_segmentation}
\par\vspace{1em}
{\centering
\setlength{\tabcolsep}{3pt}
\renewcommand{\arraystretch}{1.1}
\resizebox{\columnwidth}{!}{%
\Large
\begin{tabular}{lcccccc}
\toprule
\multirow[c]{2}{*}{\textbf{Method}} & \textbf{Token Ratio} &  \multirow[c]{2}{*}{\textbf{VMME}} & \multirow[c]{2}{*}{\textbf{MVB}} & \multirow[c]{2}{*}{\textbf{LVB}} & \multirow[c]{2}{*}{\textbf{MLVU}} & \multirow[c]{2}{*}{\textbf{Rel. Acc. (\%)}} \\
& \textbf{before GCS} & & & & \\
\midrule
Vanilla & 100\% & 61.0 & 68.3 & 58.3 & 59.3 & 100.0 \\
$C^2$ (w/o CAE) + DySeg     & 78.6\% & 53.6 & 56.5 & 51.2 & 54.2 & 87.3 \\
$C^2$ (w/o CAE)             & 71.1\% & 53.2 & 57.9 & 52.3 & 54.5 & 88.3 \\
\textbf{$C^2$ (Full)}  + DySeg        & 44.6\% & 53.4 & 59.5 & 53.2 & 55.1 & 89.7 \\
\textbf{$C^2$ (Full)}                & \textbf{42.3}\% & \textbf{55.2} & \textbf{63.4} & \textbf{55.1} & \textbf{55.3} & \textbf{92.8} \\
\bottomrule
\end{tabular}%
}
\captionof{table}{Effect of shared frame-level segmentation on \method with and without CAE at 5\% retention.}
\label{tab:motivation_study}\par}

\end{figure}
\paragraph{Results under a Fixed Visual-Token Budget}
Because the visual-token cost of Video LLMs often limits the number of sampled frames, potentially omitting important evidence, we investigate whether token compression can accommodate broader temporal context within the same LLM input budget. 
Accordingly, Tab.~\ref{tab:fixed_budget_benchmark} increases the number of sampled frames while proportionally reducing the retention ratio to keep the visual-token count approximately fixed.
\method achieves 106.5\% relative accuracy with 80 frames and further improves to 109.2\% when the temporal coverage is expanded to 320 frames, while competing methods exhibit less consistent scaling. 
As more frames are sampled, each content-specific structure accumulates evidence over a broader temporal support, so the same token budget preserves richer and more complementary information.

\subsection{Ablation Study}

\paragraph{Effect of Boundary-Induced Fragmentation}
Tab.~\ref{tab:motivation_study} evaluates the effect of shared frame-level segmentation on Qwen2.5-VL with 32 sampled frames at 5\% retention, while Fig.~\ref{fig:qualitative_segmentation} illustrates how DySeg boundaries split persistent content into fragmented candidates. 
To examine this effect, we apply DySeg from FastVID~\cite{fastvid} to impose shared frame-level segments and compare the full configuration with a variant without CAE.
The resulting increase in candidate tokens before GCS corresponds to additional boundary-fragmented candidates: 7.5\% without CAE and 2.3\% with CAE. 
Under the 5\% token budget, retaining all segment-specific candidates consumes capacity redundantly, whereas selecting only a subset risks losing evidence from unselected fragments, lowering relative accuracy by 3.1\%. 
These results demonstrate the necessity of content-specific temporal structures for addressing temporal redundancy.

\paragraph{Component Contributions of \method}
Tab.~\ref{tab:component_ablation} reports component and global-selection ablations for \method on Qwen2.5-VL using 32 frames at 5\% retention. For component variants, diversity-and-coverage selection is fixed for a budget-matched comparison. Adding CAE to bidirectional CTM raises relative accuracy from 88.3\% to 92.8\%, while adding bidirectional CTM to CAE raises it from 90.0\% to 92.8\%. With CAE and GCS fixed, bidirectional CTM improves over its unidirectional counterpart from 92.1\% to 92.8\%, confirming that bidirectional associations yield more reliable temporal structures. For global selection, DPC-KNN, diversity-only, and coverage-only strategies reach 88.2\%, 90.9\%, and 92.2\%, respectively, while GCS combines coverage and diversity, reaching 92.8\%. This suggests that jointly using both criteria benefits structure-level selection. Together, CAE preserves representative content, bidirectional CTM forms reliable structures, and GCS combines coverage and diversity for complementary gains.

\begin{table}[t]
\centering
\providecommand{\cmark}{\ding{51}}
\providecommand{\xmark}{\ding{55}}

\centering
\renewcommand{\arraystretch}{1.08}
\setlength{\tabcolsep}{3.5pt}

\resizebox{\columnwidth}{!}{%
\begin{tabular}{@{}ccc|ccccc@{}}
\toprule
\textbf{Selection}
& \textbf{CTM}
& \textbf{CAE}
& \textbf{VMME}
& \textbf{MVB}
& \textbf{LVB}
& \textbf{MLVU}
& \textbf{Rel. Acc.(\%)} \\
\midrule
\multicolumn{3}{c|}{Vanilla}
& 61.0
& 68.3
& 58.3
& 59.3
& 100.0 \\

\midrule
\rowcolor{gray!15}
\multicolumn{8}{l}{\textit{Component and transition method}} \\
\textbf{Div.\ + Cov.\ (Ours)}
& Uni.
& \xmark
& 53.7
& 55.9
& 52.1
& 54.4
& 87.5 \\

\textbf{Div.\ + Cov.\ (Ours)}
& Bi.
& \xmark
& 53.2
& 57.9
& 52.3
& 54.5
& 88.3 \\

\textbf{Div.\ + Cov.\ (Ours)}
& \xmark
& \cmark
& 53.6
& 59.7
& 53.6
& 55.2
& 90.0 \\

\textbf{Div.\ + Cov.\ (Ours)}
& Uni.
& \cmark
& 55.0
& 62.6
& 54.8
& 55.0
& 92.1 \\

\midrule
\rowcolor{gray!15}
\multicolumn{8}{l}{\textit{Global selection strategy}} \\
DPC-KNN
& Bi.
& \cmark
& 50.6
& 61.1
& 52.9
& 52.8
& 88.2 \\

Diversity-only
& Bi.
& \cmark
& 53.5
& 62.4
& 54.2
& 54.3
& 90.9 \\

Coverage-only
& Bi.
& \cmark
& 54.8
& 63.6
& 54.6
& 54.6
& 92.2 \\

\textbf{Div.\ + Cov.\ (Ours)}
& \textbf{Bi.}
& \cmark
& \textbf{55.2}
& \textbf{63.4}
& \textbf{55.1}
& \textbf{55.3}
& \textbf{92.8} \\

\bottomrule
\end{tabular}%
}
\captionof{table}{Ablation of components and global selection strategies. Uni. and Bi. denote CTM with unidirectional and bidirectional association, respectively.}
\label{tab:component_ablation}
\vspace{0.8em}
{%
\renewcommand{\arraystretch}{1.0}
\setlength{\tabcolsep}{3pt}
\resizebox{\columnwidth}{!}{%
\Large
\begin{tabular}{lcccccc}
\toprule
\multirow[c]{2}{*}{\textbf{Method}} & \multirow[c]{2}{*}{\textbf{TFLOPs}} & \textbf{Vision} & \multirow[c]{2}{*}{\textbf{Compression}} & \multirow[c]{2}{*}{\textbf{LLM Forward}} & \multirow[c]{2}{*}{\textbf{TTFT}} & \textbf{GPU} \\
& & \textbf{Encoding} & & & & \textbf{Memory} \\
\midrule
{Vanilla} & { 66.1} & { 601.8} & { 0.0} & { 874.1} & { 1483.4} & { 19.5} \\
{HoliTom} & { \textbf{3.0}} & { 618.7} & { \textbf{58.4}} & { 70.4} & { 751.5} & { 24.8} \\
{FlashVID} & { 3.5} & { 618.7} & { 61.1} & { 67.2} & { \textbf{751.0}} & { 24.7} \\
{UniComp} & { 3.5} & { 612.3} & { 136.5} & { 66.1} & { 819.5} & { 20.4} \\
\textbf{Ours} & { 3.5} & { \textbf{601.8}} & { 92.5} & { \textbf{65.5}} & { 764.1} & { \textbf{19.5}} \\
\bottomrule
\end{tabular}%
}
\caption{End-to-End efficiency of \method. Latency is reported in milliseconds (ms) and peak GPU memory in gigabytes (GB).}
\label{tab:efficiency_comparison}
}%

\end{table}

\subsection{Efficiency Analysis}
Tab.~\ref{tab:efficiency_comparison} reports end-to-end efficiency on Qwen2.5-VL with 64 sampled frames at 5\% retention, with up to 8,192 visual tokens before compression.
Without materializing attention maps, \method reaches a TTFT of 764.1~ms with 19.5~GB of peak GPU memory, using 4.4\% to 21.4\% less memory than competing compression methods at comparable TTFT and yielding a $1.94\times$ TTFT speedup over the vanilla model.

\section{Conclusion}
We presented \method, a training-free video-token compression framework that organizes visual evidence through content-specific temporal structures rather than shared frame-level segmentation. By consolidating recurring observations across temporal boundaries, \method reduces boundary-induced fragmentation and preserves broader visual coverage under a fixed token budget. On Qwen2.5-VL, it retains 92.8\% of full-token performance with 5\% of tokens, at TTFT comparable to compression baselines with lower peak memory.

\section*{Acknowledgments}
This work was partly supported by the Institute of Information \& Communications Technology Planning \& Evaluation (IITP)-ITRC (Information Technology Research Center) grant funded by the Korea government (MSIT) (IITP-2027-RS-2023-00260091, 25\%), the Institute of Information \& Communications Technology Planning \& Evaluation (IITP) grant funded by the Korea government (MSIT) (No. RS-2025-02263706, Development of an analog-digital mixed ultra-low power neuromorphic edge SoC, 25\%), the IITP grant funded by the Korea government (MSIT) (IITP-2026-RS-2026-25615271, AI Star Fellowship Support Program, 25\%) and Institute of Information \& Communications Technology Planning \& Evaluation (IITP) under the Artificial Intelligence Innovation Human Resources Development (IITP-RS-2026-25547954, 25\%) grant funded by the Korea government (MSIT).

\bibliography{aaai2027}


\clearpage
\appendix
\makeatletter
\DeclareRobustCommand{\suppTOCLink}[2]{%
  \leavevmode
  \pdfstartlink attr{/Border [0 0 0]} goto name{#1}%
  #2\pdfendlink}
\renewcommand{\addcontentsline}[3]{%
  \begingroup
    \edef\suppTOCDestination{supp.#2.\csname the#2\endcsname}%
    \pdfdest name{\suppTOCDestination} xyz%
    \addtocontents{#1}{%
      \protect\contentsline{#2}%
        {\protect\suppTOCLink{\suppTOCDestination}{#3}}%
        {\protect\suppTOCLink{\suppTOCDestination}{\thepage}}{}%
        \protected@file@percent}%
  \endgroup}
\renewcommand{\tableofcontents}{%
  {\large\scshape Contents\par}%
  \vspace{1.25em}%
  \@starttoc{toc}}
\renewcommand*\l@section[2]{%
  \ifnum \c@tocdepth >\z@
    \addpenalty\@secpenalty
    \addvspace{1.0em \@plus\p@}%
    \setlength\@tempdima{2.2em}%
    \begingroup
      \parindent\z@ \rightskip\@pnumwidth
      \parfillskip-\@pnumwidth
      \leavevmode\bfseries
      \advance\leftskip\@tempdima
      \hskip-\leftskip
      #1\nobreak\hfil
      \nobreak\hb@xt@\@pnumwidth{\hss #2\kern-\p@\kern\p@}\par
    \endgroup
  \fi}
\renewcommand*\l@subsection{\@dottedtocline{2}{2.2em}{3.3em}}
\makeatother
\setcounter{tocdepth}{2}

\onecolumn
\vspace*{0.65in}
\begin{center}
  {\LARGE\bfseries Supplementary Material\par}
\end{center}
\vspace{2.5em}
\tableofcontents
\twocolumn


\section{Additional Method Details}
\label{sec:supp_method}

\subsection{Coverage-guided Anchor Extraction}
\label{sec:supp_cae}

Coverage-guided Anchor Extraction (CAE) is the first stage of $C^2$.
Given the visual-token features $\mathbf{x}_t$ of frame $t$, CAE
returns an anchor set $\mathcal{A}_t=\{p_{t,1},\ldots,p_{t,K_t}\}$ and a normalized coverage gain $g_{t,p}$ for each selected anchor. The anchors provide the content-level units associated across frames by CTM, while their gains
measure the relative feature-space coverage accumulated within the
resulting temporal structures.

\noindent\textbf{Coverage-guided Pivot Selection.}
Let $\mathbf{Z}_t\in\mathbb{R}^{N\times D}$ denote the L2-normalized
visual-token features of frame $t$. For an index set
$\mathcal{A}\subseteq\{1,\ldots,N\}$,
$\mathbf{Z}_{t,\mathcal{A}}$ contains the corresponding token rows, and
\begin{equation}
  \mathbf{P}_{t,\mathcal{A}}
  =
  \mathbf{Z}_{t,\mathcal{A}}^\dagger
  \mathbf{Z}_{t,\mathcal{A}}
  \label{eq:supp_projector}
\end{equation}
denotes the orthogonal projector onto their span.
CAE formulates frame-wise anchor selection as the following column
subset selection problem (CSSP):
\begin{equation}
  \mathcal{A}_{t,k}^*
  =
  \arg\min_{\substack{\mathcal{A}\subseteq\{1,\ldots,N\}\\
                      |\mathcal{A}|=k}}
  \left\|
  \mathbf{Z}_t
  (\mathbf{I}-\mathbf{P}_{t,\mathcal{A}})
  \right\|_F^2.
  \label{eq:supp_cssp}
\end{equation}
This objective seeks $k$ token features whose span minimizes the
normalized feature energy left unexplained in frame $t$. Because exact
CSSP requires combinatorial search, CAE approximates it using the
greedy residual-norm pivot rule of column-pivoted QR (CPQR).
To evaluate the projection residual in token space, CAE constructs the
Gram matrix and its residual with respect to the current anchor span:
\begin{equation}
  \mathbf{G}_t=\mathbf{Z}_t\mathbf{Z}_t^\top,
  \qquad
  \mathbf{R}_{t,\mathcal{A}}
  =
  \mathbf{Z}_t
  (\mathbf{I}-\mathbf{P}_{t,\mathcal{A}})
  \mathbf{Z}_t^\top.
  \label{eq:supp_gram_residual}
\end{equation}
The trace of the residual Gram matrix equals the projection residual
in Eq.~\eqref{eq:supp_cssp}, and its $i$-th diagonal entry is the
squared residual norm of token $i$. Therefore, selecting the largest
residual diagonal implements the CPQR pivot rule.

CAE realizes this selection efficiently through diagonally pivoted
Cholesky. Let $\mathbf{d}_t^{(k)}$ contain the residual diagonal after
$k$ pivots. Starting from
$\mathbf{d}_t^{(0)}=\operatorname{diag}(\mathbf{G}_t)$, the next anchor
is selected as
\begin{equation}
  p_{t,k}
  =
  \min\left(
  \arg\max_{i\notin\mathcal{A}_t^{(k-1)}}
  d_{t,i}^{(k-1)}
  \right),
  \label{eq:supp_pivot}
\end{equation}
where ties are resolved according to the original token order. This
selects the token least covered by the anchors chosen so far.
For compactness, we suppress the frame index $t$ in the Cholesky
update. Let $\mathbf{L}^{(k-1)}$ contain the Cholesky vectors obtained
from the previous pivots. CAE removes their contribution from the
selected Gram column:
\begin{equation}
  \mathbf{r}_k
  =
  \mathbf{G}_{:,p_k}
  -
  \mathbf{L}^{(k-1)}
  \left(\mathbf{L}_{p_k,:}^{(k-1)}\right)^\top.
  \label{eq:supp_residual_column}
\end{equation}
The resulting residual column is normalized by the pivot residual and
used to update the remaining residual energy:
\begin{equation}
  \boldsymbol{\ell}_k
  =
  \frac{\mathbf{r}_k}{\sqrt{d_{p_k}^{(k-1)}}},
  \qquad
  d_i^{(k)}
  =
  d_i^{(k-1)}-\ell_{k,i}^2.
  \label{eq:supp_cholesky_update}
\end{equation}
The update implicitly applies a rank-one residual correction, allowing CAE to maintain only $\mathbf{G}$, $\mathbf{L}$, and $\mathbf{d}$ rather than repeatedly constructing the full residual matrix.
Gram-space diagonal pivoting implements the same residual-norm pivot
rule as CPQR applied to $\mathbf{Z}_t^\top$. Thus, the Gram construction introduces no additional selection approximation beyond replacing the combinatorial CSSP optimum with greedy pivoting. 

\noindent\textbf{Adaptive Stopping and Coverage Gains.}
CAE repeats the pivot selection until the selected anchors explain at
least a fraction $\gamma$ of the total frame-level feature energy:
\begin{equation}
  K_t
  =
  \min\left\{
  k:
  1-
  \frac{\operatorname{tr}(\mathbf{R}_t^{(k)})}
       {\operatorname{tr}(\mathbf{G}_t)}
  \geq\gamma
  \right\}.
  \label{eq:supp_coverage}
\end{equation}
Consequently, frames with greater feature diversity require more
anchors, whereas redundant frames reach the target coverage with fewer
pivots.
After stopping, CAE returns
$\mathcal{A}_t=\{p_{t,1},\ldots,p_{t,K_t}\}$. Each anchor is assigned
its marginal residual reduction, normalized by the total coverage
achieved by the returned anchor set:
\begin{equation}
  g_{t,p_{t,k}}
  =
  \frac{
    \operatorname{tr}(\mathbf{R}_t^{(k-1)})
    -
    \operatorname{tr}(\mathbf{R}_t^{(k)})
  }{
    \operatorname{tr}(\mathbf{G}_t)
    -
    \operatorname{tr}(\mathbf{R}_t^{(K_t)})
  }.
  \label{eq:supp_anchor_gain}
\end{equation}
The marginal reductions telescope, so the resulting gains sum to one
and express each anchor's relative contribution to the achieved
frame-level coverage. CAE therefore supplies CTM with an adaptive set
of complementary anchors and their coverage gains.

\begin{algorithm}[t]
\footnotesize
\caption{Coverage-guided Anchor Extraction}
\label{alg:supp_cae}
\begin{algorithmic}[1]
\Require $\mathbf{x}_t$, coverage threshold $\gamma$, constant $\varepsilon$
\Ensure $\mathcal{A}_t$, $\{g_{t,p}\}_{p\in\mathcal{A}_t}$

\State $\mathbf{Z}\gets\Call{RowNormalize}{\mathbf{x}_t,\varepsilon}$
\State $\mathbf{G}\gets\mathbf{Z}\mathbf{Z}^{\top}$
\State $\mathcal{A}_t\gets[\,]$, $\mathbf{L}\gets[\,]$,
       $\boldsymbol{\Delta}\gets\mathbf{0}$
\State $\mathbf{d}\gets\operatorname{diag}(\mathbf{G})$,
       $E_0\gets\sum_i d_i$

\While{$1-\sum_i d_i/E_0<\gamma$}
  \State $p\gets
    \min\left(\arg\max_{i\notin\mathcal{A}_t}d_i\right)$
  \State $E_{\mathrm{old}}\gets\sum_i d_i$
  \State $\mathbf{r}\gets
    \mathbf{G}_{:,p}-\mathbf{L}\mathbf{L}_{p,:}^{\top}$
  \State $\boldsymbol{\ell}\gets\mathbf{r}/\sqrt{d_p}$
  \State $\mathbf{L}\gets[\mathbf{L}\ \boldsymbol{\ell}]$
  \State $\mathbf{d}\gets
    [\mathbf{d}-\boldsymbol{\ell}\odot\boldsymbol{\ell}]_+$
  \State $\Delta_p\gets E_{\mathrm{old}}-\sum_i d_i$
  \State \Call{Append}{$\mathcal{A}_t,p$}
\EndWhile

\ForAll{$p\in\mathcal{A}_t$}
  \State $g_{t,p}\gets
    \Delta_p/\sum_{q\in\mathcal{A}_t}\Delta_q$
\EndFor
\State \Return $\mathcal{A}_t$, $\{g_{t,p}\}_{p\in\mathcal{A}_t}$
\end{algorithmic}
\end{algorithm}

\subsection{Reproduction Guide}
\label{sec:supp_reproduction_guide}

\noindent\textbf{Deterministic initialization of CAE.}
The first CAE pivot requires an explicit tie-breaking rule. At the first
iteration, the anchor set is empty and the residual Gram matrix is
$\mathbf{R}_t^{(0)}=\mathbf{G}_t=\mathbf{Z}_t\mathbf{Z}_t^\top$.
Because every nonzero visual-token feature is row-normalized,
$[\mathbf{G}_t]_{ii}=\|\mathbf{z}_{t,i}\|_2^2=1$ for all $i$.
Consequently, all diagonal entries are identical and the first
residual-diagonal maximization is tied. We resolve this tie
deterministically by assigning the first pivot to the first index of
the visual-token sequence, i.e., $p_{t,1}=1$. After this initialization,
all subsequent pivots are selected using the updated residual diagonal
in Eq.~\eqref{eq:supp_pivot}.

\noindent\textbf{Initialization of GCS.}
Let $\mathcal{C}_m$ denote the $m$-th temporal structure produced by
CTM. Its accumulated coverage is
\begin{equation}
  G_m=\sum_{(t,p)\in\mathcal{C}_m}g_{t,p}.
  \label{eq:supp_accumulated_coverage}
\end{equation}
The diversity of a candidate structure is evaluated relative to the
structures already selected by GCS. Therefore, the diversity term is
not defined when the selected set is empty. For the first GCS
iteration, we select the temporal structure with the largest
accumulated coverage,
\begin{equation}
  m_1=\arg\max_m G_m,
  \label{eq:supp_gcs_initialization}
\end{equation}
and initialize the selected set as
$\mathcal{S}=\{\mathcal{C}_{m_1}\}$. From the second iteration onward,
GCS evaluates both accumulated coverage and diversity for every
remaining temporal structure until the target visual-token budget is
reached.
Algorithm~\ref{alg:supp_overall_framework} summarizes the complete
$C^2$ pipeline and the two initialization rules required for exact
reproduction. The code will be released upon acceptance.

\begin{algorithm}[t]
\footnotesize
\caption{Overall Framework of $C^2$}
\label{alg:supp_overall_framework}
\begin{algorithmic}[1]
\Require Frame features $\{\mathbf{x}_{t}\}_{t=1}^{T}$, $\gamma$,
         $\tau$, $\lambda_{\mathrm{B}}$, target budget $B$
\Ensure Selected temporal-structure set $\mathcal{S}$

\Statex \textit{Coverage-guided anchor extraction}
\For{$t=1,\ldots,T$}
  \State $(\mathcal{A}_t,\{g_{t,p}\}_{p\in\mathcal{A}_t})
         \gets \Call{CAE}{\mathbf{x}_{t},\gamma}$
\EndFor

\Statex \textit{Content-specific temporal merging}
\State $\{(\mathcal{C}_m,\boldsymbol{\phi}_m)\}_{m=1}^{M}
       \gets
       \Call{CTM}{
       \{\mathbf{x}_{t,\mathcal{A}_t}\}_{t=1}^{T},
       \tau,\lambda_{\mathrm{B}}}$

\For{$m=1,\ldots,M$}
  \State $G_m\gets
         \sum_{(t,p)\in\mathcal{C}_m}g_{t,p}$
  \State $\boldsymbol{\mu}_m\gets
         \boldsymbol{\phi}_m/
         \|\boldsymbol{\phi}_m\|_2$
\EndFor

\Statex \textit{Global coverage-based selection}
\State $\mathcal{S}\gets
       \Call{GCS}{
       \{(\mathcal{C}_m,G_m,\boldsymbol{\mu}_m)\}_{m=1}^{M},
       B}$

\State \Return $\mathcal{S}$
\end{algorithmic}
\end{algorithm}

\section{Implementation Details}

\begin{table*}[!t]
\centering
\footnotesize
\setlength{\tabcolsep}{4pt}
\renewcommand{\arraystretch}{1.12}

\begin{tabularx}{\textwidth}{@{}l
>{\raggedright\arraybackslash}X
>{\raggedright\arraybackslash}X
cc@{}}
\toprule
Method
& Temporal Unit
& Compression Operation
& Cross-boundary
& Global Budget \\
\midrule

FastVID~\cite{fastvid}
& DySeg segments
& Density merging + attention selection
& \xmark
& \xmark \\

HoliTom~\cite{holitom}
& Optimized frame segments
& Spatiotemporal + inner-LLM merging
& \xmark
& \xmark \\

FlashVID~\cite{flashvid}
& DySeg segments
& Token selection + tree merging + + inner-LLM
merging
& \xmark
& \xmark \\

UniComp~\cite{unicomp}
& Semantic frame groups
& Group fusion + uniqueness compression
& \xmark
& \cmark \\

STTM~\cite{sttm}
& Multi-granular tracklets
& Quadtree + temporal merging
& \cmark
& \xmark \\

LLaVA-Scissor~\cite{llavascissor}
& Global semantic components
& Spatial-temporal SCC merging
& \cmark
& \xmark \\

\addlinespace[2pt]
FLoC~\cite{floc}
& Fixed $T$-frame blocks
& Facility-location selection
& \xmark
& \xmark$^{\dagger}$ \\

USTC~\cite{unifiedstc}
& Global token pool
& Global selection + DPC-KNN merging + + inner-LLM
merging
& \cmark
& \cmark \\

\midrule
\textbf{C$^{2}$ (Ours)}
& \textbf{Content-specific structures}
& \textbf{CAE + CTM + GCS}
& \cmark
& \cmark \\
\bottomrule
\end{tabularx}

\caption{Structural comparison of representative training-free
video-token compression methods. Cross-boundary denotes temporal
association beyond shared frame-level partitions. Global budget denotes
joint allocation over the full sampled video. $^{\dagger}$FLoC allocates
its budget independently within each block.}
\label{tab:structural_comparison}
\end{table*}

\subsection{Initialization Details}
\label{sec:supp_backbone_details}

CAE breaks the initial pivot tie by selecting the token with the
smallest position ID, while GCS initializes its selected set with the
structure having the largest accumulated coverage $G_m$.

\subsection{Benchmark Details}
\label{sec:supp_benchmark_details}

We evaluate video understanding across four complementary benchmarks:
Video-MME, LongVideoBench, MVBench, and MLVU. Together, they cover
short- and long-form videos, fine-grained temporal perception,
long-context retrieval and reasoning, and diverse real-world video
genres. We follow the official multiple-choice evaluation protocols
and report accuracy for each benchmark.

\noindent\textbf{Video-MME.}
Video-MME~\citep{fu2025video} is a broad video-understanding benchmark containing 900
videos and 2,700 manually annotated multiple-choice questions, with
three questions per video. Its videos span six
visual domains and 30 fine-grained categories, with durations ranging
from 11 seconds to one hour. The benchmark partitions videos into
short, medium, and long subsets, allowing us to analyze how token
reduction affects different temporal scales. We report the accuracy on
each duration subset and use the official overall accuracy as
\textbf{VMME} in the summary tables.

\noindent\textbf{LongVideoBench.}
LongVideoBench~\citep{wu2024longvideobench} evaluates retrieval and reasoning over long,
interleaved video-language contexts. It
contains 3,763 videos and 6,678 human-annotated multiple-choice
questions across 17 categories. The videos cover four duration ranges,
from short clips of 8--15 seconds to long videos of 15--60 minutes.
Its referring-reasoning formulation requires a model to locate the
relevant context and reason over visual details, temporal relations,
or changes across multiple scenes. We denote its official accuracy by
\textbf{LVB}.

\noindent\textbf{MVBench.}
MVBench~\citep{li2024mvbench} focuses on video-centric temporal understanding through 20
tasks that are difficult to solve from a single frame.
The benchmark comprises 3,641 videos and 4,000 multiple-choice
question--answer pairs. Its tasks cover temporal perception and
reasoning abilities such as action sequencing, action prediction,
action localization, object interaction, and state change. We report
the mean accuracy over all tasks as \textbf{MVB}.

\noindent\textbf{MLVU.}
MLVU~\citep{zhou2025mlvu} targets multi-task long-video understanding using 1,730 videos
and 3,102 questions across nine task categories.
The videos range from three minutes to more than two hours, with an
average duration of approximately 15 minutes, and include movies,
documentaries, egocentric footage, surveillance videos, cartoons, and
game videos. The tasks assess holistic understanding, retrieval of a
single critical detail, and reasoning that combines multiple events.
For the scalar \textbf{MLVU} result in our tables, we follow the official
multiple-choice accuracy protocol.

\subsection{Compared Baseline Details}
\label{sec:supp_baseline_details}

We compare $C^2$ with six recent video-token compression methods:
FastVID, HoliTom, FlashVID, UniComp, STTM, and LLaVA-Scissor. These
baselines cover complementary compression principles, including
density-based pruning, holistic and tree-based token merging,
information-uniqueness-driven compression, temporal tracklet merging,
and graph-based semantic merging.

\noindent\textbf{FastVID.}
FastVID~\citep{fastvid} performs dynamic density pruning to exploit both temporal and
visual redundancy. It first partitions a video
into temporally ordered segments to preserve its coarse temporal
structure. Within these segments, density-based pruning removes
redundant visual tokens while retaining tokens that represent
distinctive local content. This design provides an outer-LLM
compression baseline that explicitly models temporal organization
before reducing spatial redundancy.

\noindent\textbf{HoliTom.}
HoliTom~\citep{holitom} is a training-free framework that combines compression outside
and inside the language model. Its outer-LLM
stage uses global redundancy-aware temporal segmentation followed by
spatiotemporal token merging. Its inner-LLM stage further merges tokens
according to feature similarity in shallow language-model layers. We
include HoliTom to compare against a hybrid approach that jointly
reduces the initial visual sequence and intermediate token redundancy.

\noindent\textbf{FlashVID.}
FlashVID~\citep{flashvid} is a training-free spatiotemporal compression method composed
of Attention and Diversity-based Token Selection (ADTS) and Tree-based
Spatiotemporal Token Merging (TSTM). ADTS first
selects representative tokens to maintain a compact global video
description. TSTM then builds hierarchical associations among the
remaining tokens and merges fine-grained redundancy across space and
time. This baseline is particularly relevant because it also combines
representative-token selection with explicit spatiotemporal merging.

\noindent\textbf{UniComp.}
UniComp~\citep{unicomp} formulates compression around information uniqueness rather
than attention magnitude. It progressively
reduces tokens using Frame Group Fusion, which merges temporally
redundant frames; Token Allocation, which assigns larger budgets to
more distinctive frame groups; and Spatial Dynamic Compression, which
selects and fuses spatial tokens according to token-level uniqueness.
It provides a strong comparison with an adaptive, information-driven
budget allocation strategy.

\noindent\textbf{STTM.}
STTM~\citep{sttm} constructs multi-granular region tracklets
through quadtree-based spatial merging and directed temporal merging.
It associates spatially overlapping regions across adjacent frames and
controls the resulting token count through its merging parameters
rather than an explicit video-level token budget.

\noindent\textbf{LLaVA-Scissor.}
LLaVA-Scissor~\citep{llavascissor} constructs spatial and
temporal similarity graphs and merges tokens within the resulting
strongly connected components. Its retained token count is governed by
the similarity threshold used to form these semantic components rather
than a predefined output budget.

\noindent\textbf{Reproduction protocol.}
We use the official implementations and otherwise follow the
hyperparameter settings reported in the corresponding papers. For each
backbone and benchmark, every method receives the same sampled frames,
visual features, question prompt, and decoding configuration. For STTM
and LLaVA-Scissor, which do not directly enforce a fixed output budget,
we adjust only their compression-control parameters to obtain the
closest retention ratio to each target and report the actual measured
ratio. For FlashVID, we set the before-LLM expansion ratio to 1.00 so
that its number of visual tokens immediately before the LLM matches the
target pre-LLM token budget used for the other methods.

\section{Additional Related Works}
\label{sec:supp_related_paradigms}

Table~\ref{tab:structural_comparison} summarizes the structural
differences between $C^2$ and representative training-free video-token
compression methods. In particular, it compares the temporal units and
compression operations used by each method, as well as whether they
support cross-boundary temporal association and joint video-global
budget allocation. We discuss these distinctions in detail below.

\paragraph{Shared temporal units.}
FastVID introduces DySeg, which constructs a single sequence of
frame-level boundaries from adjacent-frame similarities, and FlashVID
adopts this partitioning strategy in its compression
pipeline. HoliTom similarly
optimizes a sequence of temporal intervals shared by all spatial
contents, while UniComp organizes frames into semantic groups before
allocating tokens. These methods
differ in their boundary construction and subsequent compression
operations, but share the use of frame-level temporal units. We
therefore employ DySeg as a representative intervention rather than as
a reproduction of every baseline. By imposing DySeg boundaries while
keeping CAE, CTM, GCS, and the final token budget unchanged, the
corresponding ablation isolates the effect of shared temporal boundaries
on candidate fragmentation.

\paragraph{Token-wise association and global selection.}
STTM~\citep{sttm} avoids explicit frame-level segmentation by constructing token-wise temporal groups. LLaVA-Scissor~\citep{llavascissor} instead
constructs semantic connected components without requiring positional
adjacency and merges semantically related tokens across
frames. However, its global similarity-based components do not explicitly preserve temporally supported associations, and the retained token count is primarily
controlled through a similarity threshold. $C^2$ constructs
content-specific structures through associations supported by bidirectional confidence, accumulates their temporal coverage, and
explicitly allocates a fixed video-level budget among the resulting
structures.
FLoC~\citep{floc} and USTC~\citep{unifiedstc} perform budgeted token selection at the block and video levels, respectively.
FLoC applies facility-location selection within temporal blocks and
retains selected observations without cross-frame feature
consolidation. USTC selects tokens from a global
retention pool using attention and semantic similarity and subsequently
merges unselected tokens through clustering. In
contrast, $C^2$ consolidates recurring observations into temporally
supported structures before global budget allocation, allowing
different visual contents to follow different temporal supports.

\begin{figure*}[!t]
\centering
\begin{minipage}[t]{0.25\textwidth}
  \centering
  \includegraphics[width=\linewidth]{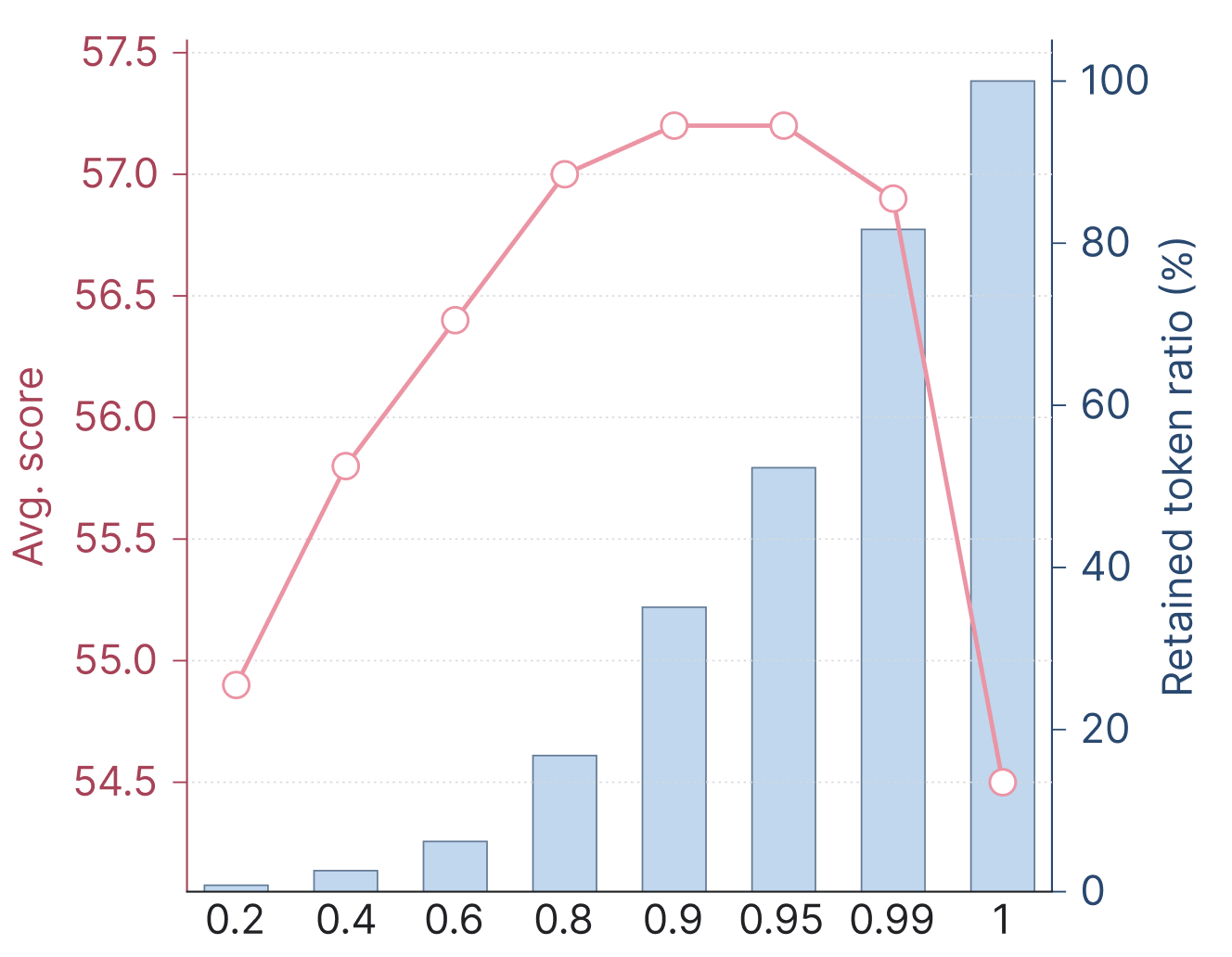}
  \par\smallskip
  \footnotesize\textbf{(a)} Target coverage $\gamma$.
\end{minipage}\hspace{0.015\textwidth}%
\begin{minipage}[t]{0.25\textwidth}
  \centering
  \includegraphics[width=\linewidth]{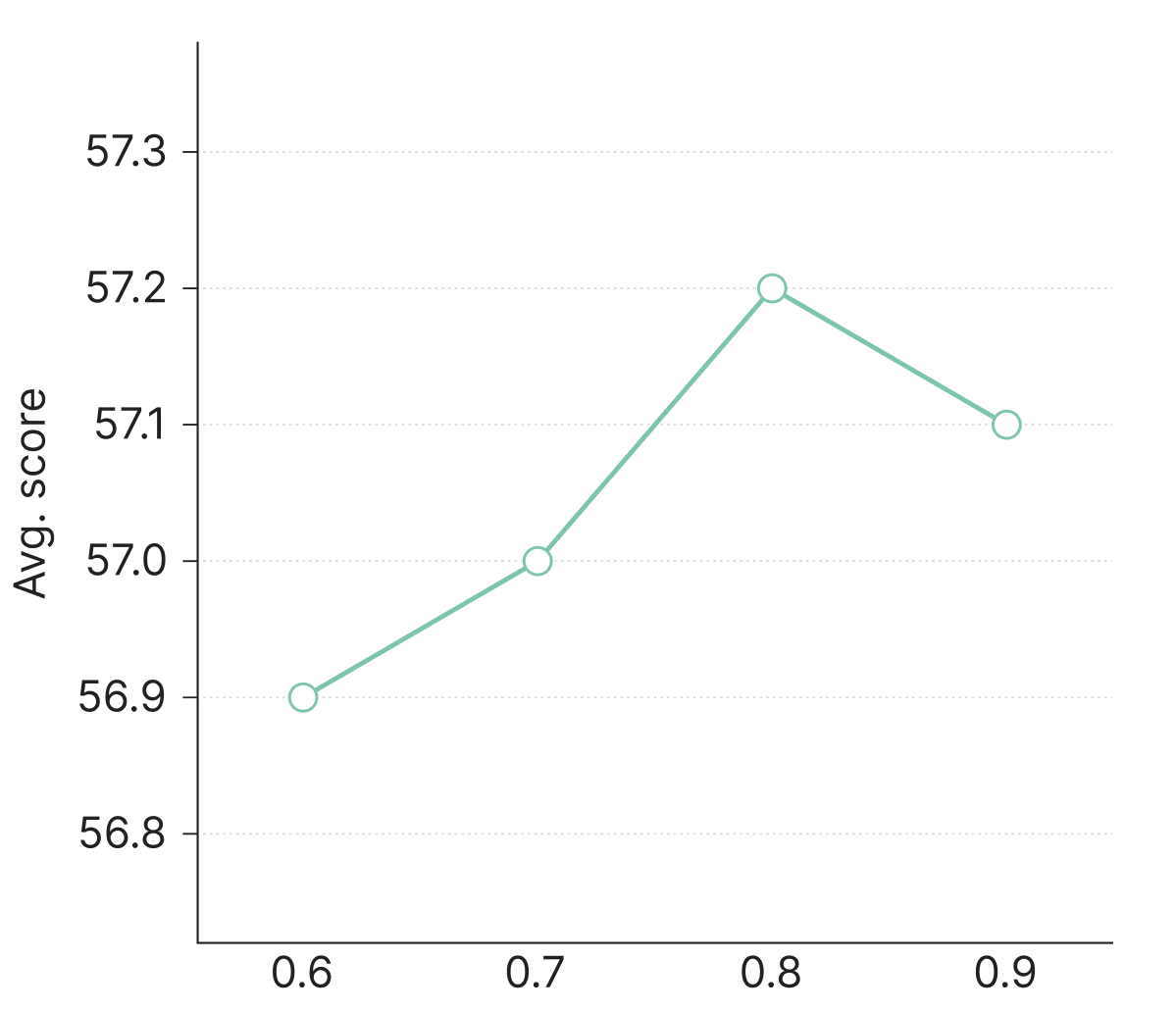}
  \par\smallskip
  \footnotesize\textbf{(b)} Bidirectional temporal threshold $\lambda_{\mathrm{B}}$.
\end{minipage}\hspace{0.015\textwidth}%
\begin{minipage}[t]{0.25\textwidth}
  \centering
  \includegraphics[width=\linewidth]{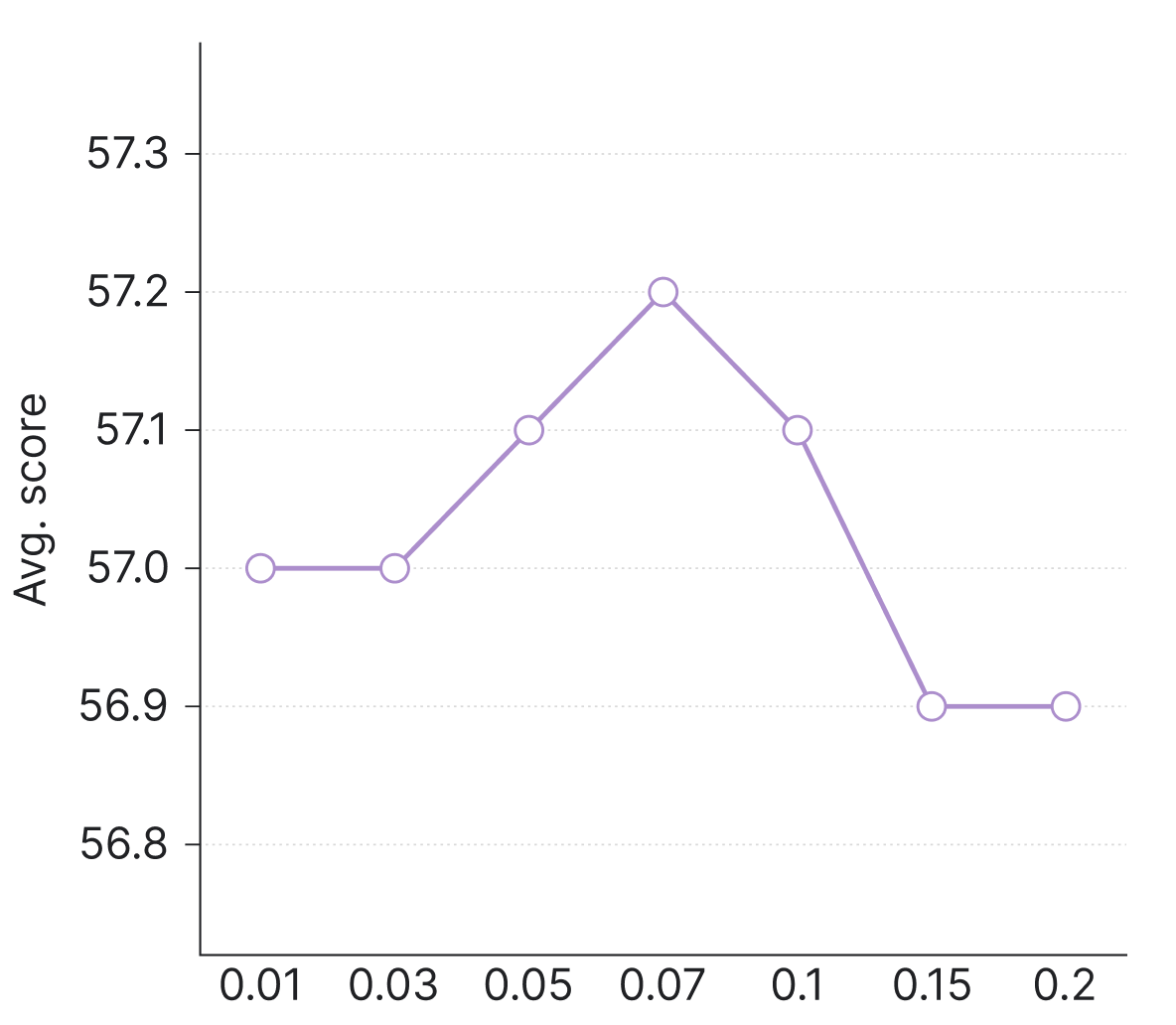}
  \par\smallskip
  \footnotesize\textbf{(c)} Temporal sensitivity $\tau$.
\end{minipage}

\caption{Sensitivity of $C^2$ to its principal hyperparameters. Avg.
Score is reported for all settings, while (a) additionally shows the
retained-token ratio.}
\label{fig:supp_hyperparameter_sensitivity}
\end{figure*}
\section{More Experimental Results}
\begin{table}[t]
\centering
\footnotesize
\renewcommand{\arraystretch}{1.1}
\setlength{\tabcolsep}{3pt}
\resizebox{\columnwidth}{!}{%
\begin{tabular}{lcccccccc}
\toprule
\multirow[c]{2.5}{*}{\textbf{Setting}}
& \multirow[c]{2.5}{*}{\textbf{TFLOPs}}
& \multirow[c]{2.5}{*}{\shortstack{\textbf{Vision}\\\textbf{Encoding}}}
& \multicolumn{3}{c}{\textbf{Compression}}
& \multirow[c]{2.5}{*}{\shortstack{\textbf{LLM}\\\textbf{Forward}}}
& \multirow[c]{2.5}{*}{\textbf{TTFT}}
& \multirow[c]{2.5}{*}{\shortstack{\textbf{GPU}\\\textbf{Memory}}} \\
\cmidrule(lr){4-6}
& & & \textbf{CAE} & \textbf{CTM} & \textbf{GCS} & & & \\
\midrule
\rowcolor{gray!15}
\multicolumn{9}{c}{\textbf{Tokens per Frame ($N$)}} \\
\midrule
N = 120
& 2.0
& 287.3
& 29.3
& 2.06
& 18.9
& 44.7
& 389.5
& 17.4 \\
N = 252
& 3.5
& 601.8
& 44.6
& 3.09
& 42.8
& 65.5
& 784.5
& 19.5 \\
N = 468
& 5.8
& 1124.5
& 87.5
& 4.63
& 121.3
& 91.2
& 1444.4
& 22.0 \\
\midrule
\rowcolor{gray!15}
\multicolumn{9}{c}{\textbf{Number of Input Frames ($F$)}}  \\
\midrule
F = 32
& 2.1
& 298.6
& 43.6
& 1.93
& 19.2
& 48.0
& 423.5
& 18.0 \\
F = 64
& 3.5
& 601.8
& 44.6
& 3.09
& 42.8
& 65.5
& 784.5
& 19.5 \\
F = 128
& 6.0
& 1199.1
& 51.1
& 5.01
& 100.6
& 103
& 1514.7
& 22.5 \\
\bottomrule
\end{tabular}%
}
\caption{Detailed end-to-end efficiency of $C^2$ under different
numbers of tokens per frame ($N$) and input frames ($F$). Latency is
reported in milliseconds (ms), peak GPU memory in gigabytes (GB), and
compression latency is decomposed into CAE, CTM, and GCS.}
\label{tab:supp_efficiency_breakdown}
\end{table}

\setcounter{dbltopnumber}{1}
\renewcommand{\dbltopfraction}{0.55}
\renewcommand{\dblfloatpagefraction}{0.75}

\subsection{More Details on Efficiency Results}
Table~\ref{tab:supp_efficiency_breakdown} provides a detailed
efficiency breakdown for $C^2$. In addition to vision encoding and LLM
forward latency, we separate the compression cost into CAE, CTM, and
GCS to show the contribution of each stage to the end-to-end runtime.
Compatible with optimized attention implementations, $C^2$ avoids
materializing or recomputing attention maps, achieving a TTFT of
764.1~ms with 19.5~GB of peak GPU memory
(Table~\ref{tab:efficiency_comparison}).
It uses 4.4\% to 21.4\% less GPU memory than competing compression
methods while maintaining comparable TTFT.
Its shorter LLM forward pass also yields a $1.94\times$ TTFT speedup
over the vanilla model.
The attention-compatible design improves end-to-end efficiency without
additional memory overhead.

\noindent\textbf{TFLOPs computation.}
We estimate the decoder computation during the prefill stage using the
sequence length after visual-token compression.
Because $C^2$ performs compression before the LLM and does not prune
tokens within the decoder, this length is constant across the $L$
decoder layers and is denoted by $n$. The total decoder cost is
\begin{equation}
  \mathrm{FLOPs}
  =L\times\left(2nd^2\left(1+\frac{g}{h}\right)
  +2n^2d+3ndm\right),
  \label{eq:supp_layer_flops}
\end{equation}
where $d$ is the hidden dimension, $m$ is the FFN intermediate
dimension, and $g$ and $h$ are the numbers of key/value and attention
heads, respectively.

\noindent\textbf{Compression complexity.}
Let $T$ be the number of input frames, $N$ the number of tokens per
frame, $D$ the feature dimension, and $K$ the number of anchors selected
per frame. Let $M$ denote the number of temporal structures and $B$ the
final token budget. CAE requires
$\mathcal{O}(TN^2D+TNK^2)$, CTM requires
$\mathcal{O}(TK^2D)$, and GCS requires $\mathcal{O}(BMD)$. The overall
time complexity is therefore
\begin{equation}
\mathcal{O}\!\left(TN^2D+TNK^2+TK^2D+BMD\right).
\label{eq:supp_compression_complexity}
\end{equation}
CAE and GCS are the main bottlenecks as the spatial-token count and the
candidate pool increase, whereas CTM remains linear in $T$ for fixed
$K$ because it compares only adjacent frames.

\noindent\textbf{Scaling with tokens per frame.}
We evaluate spatial-token scaling with Qwen2.5-VL while fixing the
number of sampled frames to $F=64$ and the visual-token retention ratio
to 5\%. We vary the maximum-pixel constraint from $100{,}352$ to
$401{,}408$, thereby changing the number of visual tokens produced by
the vision encoder. Because Qwen2.5-VL uses dynamic resolution, the
token count depends on the resolution and aspect ratio of each input
frame. Accordingly, $N$ denotes the empirical average number of
pre-compression visual tokens per frame over the evaluated samples,
rather than a fixed token-grid size.
As $N$ increases, both compression latency and TTFT increase. This
trend is primarily attributable to the greedy procedures in CAE and
GCS. CAE performs iterative coverage-guided anchor selection over a
larger token set, while GCS evaluates and selects from a larger pool of
temporal structures. CTM remains comparatively lightweight across the
evaluated settings.

\noindent\textbf{Scaling with input frames.}
We evaluate temporal scaling with Qwen2.5-VL at a fixed 5\% retention
ratio and a maximum-pixel constraint of $200{,}704$. Increasing the
number of sampled frames does not change the number of visual tokens
produced per frame, and CAE latency therefore increases only modestly
under the batched implementation. In contrast, more frames produce a
larger pool of candidate temporal structures and associated tokens for
global selection, increasing the latency of the greedy GCS stage.

\setcounter{topnumber}{4}
\setcounter{totalnumber}{6}
\renewcommand{\topfraction}{0.95}
\renewcommand{\textfraction}{0.05}
\suppressfloats[t]
\begin{table}[t]
\centering
\setlength{\tabcolsep}{3pt}
\resizebox{\columnwidth}{!}{%
\begin{tabular}{lccccccc}
\toprule
\multirow[c]{2.5}{*}{\textbf{$\gamma$}}
& \multirow[c]{1.5}{*}{\textbf{Retained Token}}
& \multirow[c]{2.5}{*}{\textbf{VMME}}
& \multirow[c]{2.5}{*}{\textbf{LVB}}
& \multirow[c]{2.5}{*}{\textbf{MVB}}
& \multirow[c]{2.5}{*}{\textbf{MLVU}}
& \multicolumn{2}{c}{\textbf{Avg.}} \\
\cmidrule(lr){7-8}
& \textbf{Ratio (\%)} & & & & & \textbf{Score} & \textbf{Rel. Acc. (\%)} \\
\midrule
Vanilla & 100.0 & 61.0 & 58.3 & 68.3 & 59.3 & 61.7 & 100.0 \\
\midrule
1.00 & 100.0 & 53.2 & 52.3 & 57.9 & 54.5 & 54.5 & 88.3 \\
0.99 & 81.7  & 54.6 & 54.8 & 63.8 & 54.6 & 56.9 & 92.2 \\
\rowcolor{green!22}
\textbf{0.95} & \textbf{52.3} & \textbf{55.2} & \textbf{55.1} &
\textbf{63.4} & \textbf{55.3} & \textbf{57.2} & \textbf{92.8} \\
0.90 & 35.1  & 54.6 & 55.4 & 63.6 & 55.0 & 57.2 & 92.7 \\
0.80 & 16.8  & 55.0 & 54.9 & 63.1 & 54.9 & 57.0 & 92.4 \\
0.60 & 6.2   & 54.0 & 54.1 & 62.2 & 55.4 & 56.4 & 91.4 \\
0.40 & 2.6   & 53.4 & 53.9 & 60.8 & 55.2 & 55.8 & 90.4 \\
0.20 & 0.8   & 52.4 & 52.4 & 60.8 & 54.0 & 54.9 & 89.0 \\
\bottomrule
\end{tabular}
}
\caption{Sensitivity to the coverage threshold $\gamma$. Retained Token
Ratio reports the percentage of candidates preserved at this stage, and
Rel. Acc. reports the average score relative to the full-token model.
\protect\colorbox{green!22}{\textbf{Best}} denotes the hyperparameter
setting with the highest Rel. Acc.}
\label{tab:supp_coverage_threshold}
\end{table}
\begin{table}[t]
\centering
\footnotesize
\setlength{\tabcolsep}{7pt}
\resizebox{\columnwidth}{!}{%
\begin{tabular}{lcccccc}
\toprule
\multirow{2.5}{*}{\textbf{$\tau$}}
& \multirow{2.5}{*}{\textbf{VMME}}
& \multirow{2.5}{*}{\textbf{LVB}}
& \multirow{2.5}{*}{\textbf{MVB}}
& \multirow{2.5}{*}{\textbf{MLVU}}
& \multicolumn{2}{c}{\textbf{Avg.}} \\
\cmidrule(lr){6-7}
& & & & & \textbf{Score} & \textbf{Rel. Acc. (\%)} \\
\midrule
Vanilla & 61.0 & 58.3 & 68.3 & 59.3 & 61.7 & 100.0 \\
\midrule
0.01 & 54.7 & 55.2 & 63.2 & 54.8 & 57.0 & 92.4 \\
0.03 & 55.1 & 54.9 & 63.3 & 54.6 & 57.0 & 92.4 \\
0.05 & 54.8 & 54.7 & 63.9 & 54.8 & 57.1 & 92.5 \\
\rowcolor{green!22}
\textbf{0.07} & \textbf{55.2} & \textbf{55.1} & \textbf{63.4} &
\textbf{55.3} & \textbf{57.2} & \textbf{92.8} \\
0.1  & 54.9 & 55.1 & 63.5 & 54.8 & 57.1 & 92.5 \\
0.15 & 54.8 & 54.5 & 63.7 & 54.8 & 56.9 & 92.2 \\
0.2  & 54.8 & 54.5 & 63.7 & 54.8 & 56.9 & 92.2 \\
\bottomrule
\end{tabular}
}
\caption{Sensitivity to the temporal sensitivity $\tau$. Rel. Acc.
reports the average score relative to the full-token model.
\protect\colorbox{green!22}{\textbf{Best}} denotes the hyperparameter
setting with the highest Rel. Acc.}
\label{tab:supp_transport_tau}
\end{table}
\begin{table}[!t]
\centering
\footnotesize
\setlength{\tabcolsep}{7pt}
\resizebox{\columnwidth}{!}{%
\begin{tabular}{lcccccc}
\toprule
\multirow{2.5}{*}{\shortstack{$\lambda_{\mathrm{B}}$}}
& \multirow{2.5}{*}{\textbf{VMME}}
& \multirow{2.5}{*}{\textbf{LVB}}
& \multirow{2.5}{*}{\textbf{MVB}}
& \multirow{2.5}{*}{\textbf{MLVU}}
& \multicolumn{2}{c}{\textbf{Avg.}} \\
\cmidrule(lr){6-7}
& & & & & \textbf{Score} & \textbf{Rel. Acc. (\%)} \\
\midrule
Vanilla & 61.0 & 58.3 & 68.3 & 59.3 & 61.7 & 100.0 \\
\midrule
0.6 & 54.8 & 55.2 & 63.3 & 54.4 & 56.9 & 92.2 \\
0.7 & 54.8 & 54.9 & 63.5 & 54.7 & 57.0 & 92.4 \\
\rowcolor{green!22}
\textbf{0.8} & \textbf{55.2} & \textbf{55.1} & \textbf{63.4} &
\textbf{55.3} & \textbf{57.2} & \textbf{92.8} \\
0.9 & 54.5 & 55.0 & 63.6 & 55.1 & 57.1 & 92.5 \\
\bottomrule
\end{tabular}
}
\caption{Sensitivity to the bidirectional temporal threshold
$\lambda_{\mathrm{B}}$. Rel. Acc. reports the average score relative to
the full-token model. \protect\colorbox{green!22}{\textbf{Best}} denotes
the hyperparameter setting with the highest Rel. Acc.}
\label{tab:supp_confidence_cutoff}
\end{table}

\subsection{Hyperparameter Analysis}
Figure~\ref{fig:supp_hyperparameter_sensitivity} summarizes the
sensitivity trends reported in the following tables.
We analyze the sensitivity of $C^2$ to the target coverage $\gamma$,
the temporal sensitivity $\tau$, and the bidirectional temporal
threshold $\lambda_{\mathrm{B}}$ while keeping the remaining
configuration fixed. Overall, the results show broad stable regions
rather than sharp optima, indicating that the method does not require
fine-grained hyperparameter tuning.

\noindent\textbf{Target coverage.}
Table~\ref{tab:supp_coverage_threshold} shows the trade-off between the
target coverage $\gamma$ and the percentage of candidates retained
at this stage. Lowering $\gamma$ monotonically reduces the retained
percentage from 100.0\% at $\gamma=1.00$ to 0.8\% at $\gamma=0.20$.
A moderate threshold of $\gamma=0.95$ achieves the best relative
accuracy of 92.8\%, while retaining 52.3\% of the candidates. Reducing
the threshold to 0.90 yields a similar average score with fewer retained
candidates, whereas more aggressive settings below 0.80 gradually
degrade performance by discarding useful coverage information.

\noindent\textbf{Temporal sensitivity.}
As reported in Table~\ref{tab:supp_transport_tau}, performance is
stable over a wide range of $\tau$. The average score varies by only
0.3 points across values from 0.01 to 0.2, and relative accuracy remains
between 92.2\% and 92.8\%. The best result is obtained at
$\tau=0.07$, with an average score of 57.2. Both smaller and larger
values remain competitive, suggesting that the transport-based
association is robust to the precise temporal sensitivity.

\noindent\textbf{Bidirectional temporal threshold.}
Table~\ref{tab:supp_confidence_cutoff} exhibits a similarly stable
trend for $\lambda_{\mathrm{B}}$. Changing the threshold from 0.6 to
0.9 produces average scores between 56.9 and 57.2. The best result is
achieved at $\lambda_{\mathrm{B}}=0.8$, which retains 92.8\% relative
accuracy, while the neighboring settings differ by at most 0.3 points.
We therefore set the coverage threshold to $\gamma=0.95$, the
bidirectional temporal threshold to $\lambda_{\mathrm{B}}=0.8$, and
the temporal sensitivity to $\tau=0.07$ in all experiments.

\begin{table*}[!t]
\centering
\renewcommand{\arraystretch}{0.58}
\resizebox{\textwidth}{!}{%
\begin{tabular}{lcccccccccc}
\toprule
\multirow[c]{2.5}{*}{\textbf{Method}}
& \multirow[c]{1.5}{*}{\textbf{Retention}}
& \multicolumn{4}{c}{\textbf{VideoMME}}
& \multirow[c]{1.5}{*}{\textbf{LongVideo}}
& \multirow[c]{2.5}{*}{\textbf{MVBench}}
& \multirow[c]{2.5}{*}{\textbf{MLVU}}
& \multicolumn{2}{c}{\textbf{Avg.}} \\
\cmidrule(lr){3-6} \cmidrule(lr){10-11}
& \textbf{Ratio} & \textbf{Overall} & \textbf{Short}
& \textbf{Medium} & \textbf{Long} & \textbf{Bench} & &
& \textbf{Score} & \textbf{Rel. Acc. (\%)} \\
\midrule
\textbf{Vanilla} & 100\% & 61.0 & 72.4 & 60.9 & 49.7 & 58.3 & 68.3 & 59.3 & 61.7 & 100 \\
\midrule
\textbf{STTM} & 20.8\% & 57.0 & 66.4 & 54.3 & 50.1 & 55.9 & 61.8 & 55.6 & 57.6 & 93.3 \\
\textbf{LLaVA-Scissor} & 21.2\% & 56.6 & 65.8 & 55.3 & 48.7 & 56.0 & 61.4 & 58.0 & 58.0 & 94.0 \\
\textbf{FastVID} & \multirow[c]{5}{*}{20\%}
& 56.9 & 66.1 & 55.3 & 48.2 & 57.2 & 65.6 & 57.1 & 59.2 & 95.9 \\
\textbf{HoliTom} &
& 53.7 & 62.7 & 51.9 & 46.7 & 54.6 & 61.6 & 56.8 & 56.7 & 91.8 \\
\textbf{FlashVID} &
& 57.2 & 67.4 & 56.0 & 48.1
& \cellcolor{green!22}\textbf{57.7}
& \cellcolor{green!22}\textbf{66.5} & 58.4 & 60.0 & 97.1 \\
\textbf{UniComp} &
& 58.2 & 68.4 & 55.0 & \cellcolor{green!22}\textbf{51.2}
& 56.5 & 62.3 & 57.1 & 58.5 & 94.8 \\
\textbf{$C^2$ (Ours)} &
& \cellcolor{green!22}\textbf{58.8}
& \cellcolor{green!22}\textbf{69.9}
& \cellcolor{green!22}\textbf{58.2} & 49.2
& \cellcolor{green!22}\textbf{57.7} & 65.6
& \cellcolor{green!22}\textbf{59.0}
& \cellcolor{green!22}\textbf{60.3}
& \cellcolor{green!22}\textbf{97.7} \\
\midrule
\textbf{STTM} & 11.3\% & 54.8 & 64.2 & 52.0 & 47.2 & 53.8 & 60.1 & 55.3 & 56.0 & 90.8 \\
\textbf{LLaVA-Scissor} & 10.3\% & 54.5 & 63.3 & 53.3 & 46.9 & 54.2 & 59.3 & 56.6 & 56.2 & 91.0 \\
\textbf{FastVID} & \multirow[c]{5}{*}{10\%}
& 54.7 & 64.1 & 52.7 & 47.4 & 55.3 & 64.0 & 55.8 & 57.5 & 93.1 \\
\textbf{HoliTom} &
& 52.1 & 61.3 & 50.1 & 44.8 & 52.1 & 57.4 & 55.1 & 54.2 & 87.8 \\
\textbf{FlashVID} &
& 54.7 & 65.0 & 52.8 & 46.2 & 56.6
& \cellcolor{green!22}\textbf{64.9}
& \cellcolor{green!22}\textbf{57.1} & 58.3 & 94.5 \\
\textbf{UniComp} &
& 56.4 & 67.2 & 52.2 & \cellcolor{green!22}\textbf{49.9}
& 53.3 & 59.6 & 55.7 & 56.2 & 91.1 \\
\textbf{$C^2$ (Ours)} &
& \cellcolor{green!22}\textbf{57.3}
& \cellcolor{green!22}\textbf{68.7}
& \cellcolor{green!22}\textbf{55.7} & 47.7
& \cellcolor{green!22}\textbf{56.9} & 64.5
& \cellcolor{green!22}\textbf{57.1}
& \cellcolor{green!22}\textbf{59.0}
& \cellcolor{green!22}\textbf{95.5} \\
\midrule
\textbf{STTM} & 5.9\% & 51.3 & 59.4 & 50.9 & 46.4 & 51.9 & 55.6 & 54.6 & 53.4 & 86.5 \\
\textbf{LLaVA-Scissor} & 5.1\% & 52.6 & 60.3 & 51.6 & 45.9 & 51.6 & 57.9 & 54.4 & 54.1 & 87.7 \\
\textbf{FastVID} & \multirow[c]{5}{*}{5\%}
& 51.5 & 58.9 & 50.4 & 45.1 & 52.9 & 60.7 & 53.0 & 54.5 & 88.3 \\
\textbf{HoliTom} &
& 50.6 & 58.4 & 49.2 & 44.1 & 48.8 & 51.4 & 52.0 & 50.7 & 82.1 \\
\textbf{FlashVID} &
& 52.4 & 61.3 & 50.0 & 45.9 & 55.0 & 63.2 & 54.6 & 56.3 & 91.2 \\
\textbf{UniComp} &
& 54.9 & \cellcolor{green!22}\textbf{65.4} & 50.4
& \cellcolor{green!22}\textbf{48.7} & 49.7 & 56.8 & 53.3 & 53.7 & 87.0 \\
\textbf{$C^2$ (Ours)} &
& \cellcolor{green!22}\textbf{55.2} & 65.2
& \cellcolor{green!22}\textbf{53.1} & 47.3
& \cellcolor{green!22}\textbf{55.1}
& \cellcolor{green!22}\textbf{63.4}
& \cellcolor{green!22}\textbf{55.3}
& \cellcolor{green!22}\textbf{57.2}
& \cellcolor{green!22}\textbf{92.8} \\
\midrule
\textbf{STTM} & 3.1\% & 50.0 & 56.2 & 48.4 & 45.2 & 46.3 & 52.9 & 52.8 & 50.8 & 81.8 \\
\textbf{LLaVA-Scissor} & 2.6\% & 50.7 & 57.6 & 49.7 & 45.0 & 50.2 & 55.0 & 53.7 & 52.4 & 84.9 \\
\textbf{FastVID} & \multirow[c]{5}{*}{2.5\%}
& 50.9 & 56.9 & 50.2 & 45.7 & 50.4 & 56.7 & 52.2 & 52.5 & 85.1 \\
\textbf{HoliTom} &
& 49.4 & 54.3 & 48.7 & 45.1 & 48.8 & 52.0 & 51.2 & 50.4 & 81.6 \\
\textbf{FlashVID} &
& 51.8 & 60.1 & 50.2 & 46.0 & 52.2 & 60.0 & 53.2 & 54.3 & 88.0 \\
\textbf{UniComp} &
& 52.1 & 59.6 & 50.0 & \cellcolor{green!22}\textbf{46.9}
& 47.4 & 53.7 & 50.0 & 50.8 & 82.3 \\
\textbf{$C^2$ (Ours)} &
& \cellcolor{green!22}\textbf{52.7}
& \cellcolor{green!22}\textbf{62.0}
& \cellcolor{green!22}\textbf{51.1}
& \cellcolor{green!22}\textbf{46.9}
& \cellcolor{green!22}\textbf{52.3}
& \cellcolor{green!22}\textbf{61.0}
& \cellcolor{green!22}\textbf{53.9}
& \cellcolor{green!22}\textbf{55.0}
& \cellcolor{green!22}\textbf{89.1} \\
\bottomrule
\end{tabular}%
}
\caption{Video understanding results on Qwen2.5-VL with additional
comparison methods across different visual-token retention ratios. Rel.
Acc. reports the average score relative to the full-token model.
\protect\colorbox{green!22}{\textbf{Best}} denotes the best result
within each retention setting.}
\label{tab:qwen25_vl_additional_benchmark}
\end{table*}
\begin{table*}[!t]
\centering
\renewcommand{\arraystretch}{0.80}
\resizebox{\textwidth}{!}{%
\begin{tabular}{lcccccccccc}
\toprule
\multirow[c]{2.5}{*}{\textbf{Method}} & \multirow[c]{1.5}{*}{\textbf{Retention}} & \multicolumn{4}{c}{\textbf{VideoMME}} & \multirow[c]{1.5}{*}{\textbf{LongVideo}} & \multirow[c]{2.5}{*}{\textbf{MVBench}} & \multirow[c]{2.5}{*}{\textbf{MLVU}} & \multicolumn{2}{c}{\textbf{Avg.}} \\
\cmidrule(lr){3-6} \cmidrule(lr){10-11}
& \textbf{Ratio} & \textbf{Overall} & \textbf{Short} & \textbf{Medium} & \textbf{Long} & \textbf{Bench} & & & \textbf{Score} & \textbf{Rel. Acc. (\%)} \\
\midrule
\textbf{Vanilla} & 100\% & 58.6 & 70.1 & 56.7 & 48.9 & 56.6 & 58.4 & 63.1 & 59.2 & 100 \\
\midrule
\textbf{FastVID}  & \multirow[c]{5}{*}{20\%} & 57.4 & 69.0 & 55.6 & 47.7 & 57.2 & 58.1 & 61.2 & 58.5 & 98.8 \\
\textbf{HoliTom}  & & 58.7 & 70.4 & 56.8 & 48.9 & 55.9 & \cellcolor{green!22}\textbf{58.2} & 62.8 & 58.9 & 99.5 \\
\textbf{FlashVID} & & 58.6 & 70.7 & 55.8 & \cellcolor{green!22}\textbf{49.4} & 56.9 & 58.1 & \cellcolor{green!22}\textbf{63.0} & 59.1 & \cellcolor{green!22}\textbf{100.0} \\
\textbf{UniComp}  & & \cellcolor{green!22}\textbf{58.8} & \cellcolor{green!22}\textbf{71.2} & \cellcolor{green!22}\textbf{57.4} & 47.7 & 57.5 & 57.2 & 62.9 & 59.1 & 99.9 \\
\textbf{$C^2$ (Ours)} & & 58.7 & 70.3 & 57.0 & 48.9 & \cellcolor{green!22}\textbf{58.1} & 57.5 & 62.6 & \cellcolor{green!22}\textbf{59.2} & \cellcolor{green!22}\textbf{100} \\
\midrule
\textbf{FastVID}  & \multirow[c]{5}{*}{10\%} & 57.6 & 67.6 & 56.4 & 48.7 & 55.4 & \cellcolor{green!22}\textbf{57.1} & 60.5 & 57.6 & 97.4 \\
\textbf{HoliTom}  & & 57.3 & 67.3 & 56.8 & 47.9 & 55.7 & 57.0 & 60.4 & 57.6 & 97.3 \\
\textbf{FlashVID} & & 56.8 & 66.7 & 55.0 & \cellcolor{green!22}\textbf{48.8} & 54.7 & 56.1 & \cellcolor{green!22}\textbf{61.8} & 57.4 & 96.9 \\
\textbf{UniComp}  & & 55.5 & 65.9 & 53.6 & 47.0 & 55.7 & 56.4 & 61.5 & 57.3 & 96.8 \\
\textbf{$C^2$ (Ours)} & & \cellcolor{green!22}\textbf{58.0} & \cellcolor{green!22}\textbf{68.6} & \cellcolor{green!22}\textbf{57.2} & 48.3 & \cellcolor{green!22}\textbf{57.3} & 56.7 & 60.7 & \cellcolor{green!22}\textbf{58.2} & \cellcolor{green!22}\textbf{98.3} \\
\midrule
\textbf{FastVID}  & \multirow[c]{5}{*}{5\%} & 53.7 & 63.4 & 52.6 & 45.1 & 51.2 & 53.6 & 57.0 & 53.9 & 91.0 \\
\textbf{HoliTom}  & & 54.4 & 63.2 & \cellcolor{green!22}\textbf{52.8} & \cellcolor{green!22}\textbf{47.2} & 53.3 & 55.1 & 59.7 & 55.6 & 94.0 \\
\textbf{FlashVID} & & 52.1 & 60.3 & 50.3 & 45.8 & 52.7 & 54.2 & \cellcolor{green!22}\textbf{59.8} & 54.7 & 92.4 \\
\textbf{UniComp}  & & 54.2 & 64.4 & 52.0 & 46.2 & 52.9 & 54.2 & 59.3 & 55.1 & 93.2 \\
\textbf{$C^2$ (Ours)} & & \cellcolor{green!22}\textbf{54.5} & \cellcolor{green!22}\textbf{64.7} & 52.2 & 46.6 & \cellcolor{green!22}\textbf{54.2} & \cellcolor{green!22}\textbf{56.0} & 59.3 & \cellcolor{green!22}\textbf{56.0} & \cellcolor{green!22}\textbf{94.6} \\
\midrule
\textbf{FastVID}  & \multirow[c]{5}{*}{2.5\%} & 49.2 & 54.6 & 49.2 & 43.9 & 47.3 & 49.2 & 53.0 & 49.7 & 83.9 \\
\textbf{HoliTom}  & & 51.9 & 59.0 & \cellcolor{green!22}\textbf{50.9} & 45.8 & 51.5 & 53.1 & 57.3 & 53.5 & 90.3 \\
\textbf{FlashVID} & & 49.8 & 56.7 & 48.9 & 43.9 & 48.6 & 49.7 & 56.1 & 51.0 & 86.3 \\
\textbf{UniComp}  & & 50.6 & 60.0 & 47.6 & 44.2 & 51.7 & 52.2 & 57.4 & 53.0 & 89.5 \\
\textbf{$C^2$ (Ours)} & & \cellcolor{green!22}\textbf{52.6} & \cellcolor{green!22}\textbf{60.8} & 50.7 & \cellcolor{green!22}\textbf{46.4} & \cellcolor{green!22}\textbf{51.9} & \cellcolor{green!22}\textbf{53.3} & \cellcolor{green!22}\textbf{57.5} & \cellcolor{green!22}\textbf{53.8} & \cellcolor{green!22}\textbf{91.0} \\
\bottomrule
\end{tabular}%
}
\caption{Video understanding results on LLaVA-OneVision across
different visual-token retention ratios. Rel. Acc. reports the average
score relative to the corresponding full-token model.
\protect\colorbox{green!22}{\textbf{Best}} denotes the best result within
each model and retention setting.}
\label{tab:llava_ov_video_benchmark}
\end{table*}
\begin{table*}[!t]
\centering
\renewcommand{\arraystretch}{0.80}
\resizebox{\textwidth}{!}{%
\begin{tabular}{lcccccccccc}
\toprule
\multirow[c]{2.5}{*}{\textbf{Method}} & \multirow[c]{1.5}{*}{\textbf{Retention}} & \multicolumn{4}{c}{\textbf{VideoMME}} & \multirow[c]{1.5}{*}{\textbf{LongVideo}} & \multirow[c]{2.5}{*}{\textbf{MVBench}} & \multirow[c]{2.5}{*}{\textbf{MLVU}} & \multicolumn{2}{c}{\textbf{Avg.}} \\
\cmidrule(lr){3-6} \cmidrule(lr){10-11}
& \textbf{Ratio} & \textbf{Overall} & \textbf{Short} & \textbf{Medium} & \textbf{Long} & \textbf{Bench} & & & \textbf{Score} & \textbf{Rel. Acc. (\%)} \\
\midrule
\textbf{Vanilla} & 100\% & 63.7 & 76.2 & 61.3 & 53.6 & 59.2 & 60.9 & 66.0 & 62.5 & 100 \\
\midrule
\textbf{FastVID}  & \multirow[c]{5}{*}{20\%} & 61.1 & 73.2 & 59.4 & 50.7 & 57.4 & 60.7 & 64.4 & 60.9 & 97.5 \\
\textbf{HoliTom}  & & 62.1 & \cellcolor{green!22}\textbf{74.9} & 60.4 & 50.9 & 57.7 & \cellcolor{green!22}\textbf{60.9} & 62.0 & 60.7 & 97.2 \\
\textbf{FlashVID} & & 61.6 & 72.6 & 60.3 & 52.0 & 57.4 & 60.3 & 63.7 & 60.8 & 97.3 \\
\textbf{UniComp}  & & 60.6 & 71.4 & 59.6 & 50.7 & 57.8 & 57.4 & 64.1 & 60.0 & 96.0 \\
\textbf{$C^2$ (Ours)} & & \cellcolor{green!22}\textbf{63.2} & 74.6 & \cellcolor{green!22}\textbf{62.4} & \cellcolor{green!22}\textbf{52.7} & \cellcolor{green!22}\textbf{58.0} & 60.5 & \cellcolor{green!22}\textbf{64.7} & \cellcolor{green!22}\textbf{61.6} & \cellcolor{green!22}\textbf{98.6} \\
\midrule
\textbf{FastVID}  & \multirow[c]{5}{*}{10\%} & 60.3 & \cellcolor{green!22}\textbf{71.8} & 58.4 & 50.8 & 56.7 & 58.8 & 60.9 & 59.2 & 94.8 \\
\textbf{HoliTom}  & & 60.1 & 70.8 & 59.0 & 50.4 & 55.9 & 59.4 & 58.9 & 58.6 & 93.8 \\
\textbf{FlashVID} & & 59.7 & 71.4 & 57.9 & 49.8 & 56.5 & 59.0 & 62.4 & 59.4 & 95.1 \\
\textbf{UniComp}  & & 59.4 & 70.9 & 57.4 & 50.0 & 56.7 & 56.5 & 61.0 & 58.4 & 93.5 \\
\textbf{$C^2$ (Ours)} & & \cellcolor{green!22}\textbf{61.2} & 71.7 & \cellcolor{green!22}\textbf{59.2} & \cellcolor{green!22}\textbf{50.9} & \cellcolor{green!22}\textbf{57.0} & \cellcolor{green!22}\textbf{59.5} & \cellcolor{green!22}\textbf{63.0} & \cellcolor{green!22}\textbf{60.2} & \cellcolor{green!22}\textbf{96.4} \\
\midrule
\textbf{FastVID}  & \multirow[c]{5}{*}{5\%} & 58.1 & 69.1 & 56.8 & 48.4 & 53.5 & 57.8 & 57.7 & 56.8 & 90.9 \\
\textbf{HoliTom}  & & 59.1 & 70.2 & 56.3 & 49.6 & 54.5 & 57.1 & 56.2 & 56.7 & 90.8 \\
\textbf{FlashVID} & & 56.8 & 66.0 & 55.2 & 49.1 & 53.1 & 57.3 & 57.0 & 56.0 & 89.8 \\
\textbf{UniComp}  & & 57.4 & 66.6 & 56.4 & 49.3 & 54.4 & 55.1 & 59.6 & 56.6 & 90.7 \\
\textbf{$C^2$ (Ours)} & & \cellcolor{green!22}\textbf{59.7} & \cellcolor{green!22}\textbf{71.4} & \cellcolor{green!22}\textbf{58.2} & \cellcolor{green!22}\textbf{50.6} & \cellcolor{green!22}\textbf{55.9} & \cellcolor{green!22}\textbf{58.1} & \cellcolor{green!22}\textbf{59.8} & \cellcolor{green!22}\textbf{58.4} & \cellcolor{green!22}\textbf{93.5} \\
\midrule
\textbf{FastVID}  & \multirow[c]{5}{*}{2.5\%} & 55.3 & 64.3 & 55.0 & 46.4 & 51.6 & 54.8 & 54.0 & 53.9 & 86.3 \\
\textbf{HoliTom}  & & 55.4 & 66.9 & 53.4 & 46.0 & 52.6 & 55.9 & 54.4 & 54.6 & 87.4 \\
\textbf{FlashVID} & & 52.7 & 59.3 & 52.8 & 46.0 & 50.6 & 46.0 & 55.9 & 51.3 & 82.1 \\
\textbf{UniComp}  & & 54.2 & 62.9 & 52.6 & 47.2 & 52.9 & 52.9 & 55.6 & 53.9 & 86.3 \\
\textbf{$C^2$ (Ours)} & & \cellcolor{green!22}\textbf{58.5} & \cellcolor{green!22}\textbf{68.8} & \cellcolor{green!22}\textbf{57.2} & \cellcolor{green!22}\textbf{49.4} & \cellcolor{green!22}\textbf{54.3} & \cellcolor{green!22}\textbf{56.1} & \cellcolor{green!22}\textbf{57.5} & \cellcolor{green!22}\textbf{56.6} & \cellcolor{green!22}\textbf{90.6} \\
\bottomrule
\end{tabular}%
}
\caption{Video understanding results on LLaVA-Video across different
visual-token retention ratios. Rel. Acc. reports the average score
relative to the corresponding full-token model.
\protect\colorbox{green!22}{\textbf{Best}} denotes the best result within
each model and retention setting.}
\label{tab:supp_llava_video_benchmark}
\end{table*}
\begin{table*}[!t]
\centering
\renewcommand{\arraystretch}{0.80}
\resizebox{\textwidth}{!}{%
\begin{tabular}{lcccccccccc}
\toprule
\multirow[c]{2.5}{*}{\textbf{Method}} & \multirow[c]{1.5}{*}{\textbf{Retention}} & \multicolumn{4}{c}{\textbf{VideoMME}} & \multirow[c]{1.5}{*}{\textbf{LongVideo}} & \multirow[c]{2.5}{*}{\textbf{MVBench}} & \multirow[c]{2.5}{*}{\textbf{MLVU}} & \multicolumn{2}{c}{\textbf{Avg.}} \\
\cmidrule(lr){3-6} \cmidrule(lr){10-11}
& \textbf{Ratio} & \textbf{Overall} & \textbf{Short} & \textbf{Medium} & \textbf{Long} & \textbf{Bench} & & & \textbf{Score} & \textbf{Rel. Acc. (\%)} \\
\midrule
\textbf{Vanilla} & 100\% & 64.1 & 77.1 & 59.9 & 55.4 & 59.3 & 68.7 & 63.2 & 63.8 & 100 \\
\midrule
\textbf{FastVID} & \multirow[c]{5}{*}{20\%} & 59.7 & 70.4 & 54.8 & \cellcolor{green!22}\textbf{53.8} & 56.7 & 66.3 & 59.0 & 60.4 & 94.7 \\
\textbf{HoliTom} & & 59.3 & 71.3 & 54.4 & 52.0 & 56.6 & 65.9 & 59.9 & 60.4 & 94.7 \\
\textbf{FlashVID} & & 60.4 & 73.3 & 56.1 & 51.7 & 57.1 & 66.7 & \cellcolor{green!22}\textbf{60.2} & 61.1 & 95.7 \\
\textbf{UniComp} & & 59.8 & 72.0 & 55.6 & 51.9 & 55.5 & 66.9 & 59.2 & 60.4 & 94.6 \\
\textbf{$C^2$ (Ours)} & & \cellcolor{green!22}\textbf{61.6} & \cellcolor{green!22}\textbf{74.0} & \cellcolor{green!22}\textbf{57.8} & 52.9 & \cellcolor{green!22}\textbf{58.2} & \cellcolor{green!22}\textbf{67.8} & 59.6 & \cellcolor{green!22}\textbf{61.8} & \cellcolor{green!22}\textbf{96.8} \\
\midrule
\textbf{FastVID} & \multirow[c]{5}{*}{10\%} & 56.2 & 66.3 & 52.7 & 49.6 & 55.6 & 64.2 & 56.4 & 58.1 & 91.0 \\
\textbf{HoliTom} & & 56.8 & 67.3 & 52.8 & 50.2 & 55.2 & 63.9 & 57.6 & 58.4 & 91.5 \\
\textbf{FlashVID} & & 58.4 & 69.3 & 53.3 & \cellcolor{green!22}\textbf{52.4} & 55.9 & 65.1 & \cellcolor{green!22}\textbf{58.4} & 59.4 & 93.1 \\
\textbf{UniComp} & & 57.9 & 68.1 & 53.4 & 52.2 & 53.7 & 64.8 & 56.4 & 58.2 & 91.2 \\
\textbf{$C^2$ (Ours)} & & \cellcolor{green!22}\textbf{58.5} & \cellcolor{green!22}\textbf{69.9} & \cellcolor{green!22}\textbf{54.3} & 51.3 & \cellcolor{green!22}\textbf{56.1} & \cellcolor{green!22}\textbf{65.9} & 57.6 & \cellcolor{green!22}\textbf{59.5} & \cellcolor{green!22}\textbf{93.3} \\
\midrule
\textbf{FastVID} & \multirow[c]{5}{*}{5\%} & 53.2 & 60.9 & 50.6 & 48.2 & 54.3 & 60.1 & 55.8 & 55.9 & 87.5 \\
\textbf{HoliTom} & & 55.1 & 64.6 & 51.4 & 49.2 & 52.7 & 62.1 & 53.8 & 55.9 & 87.6 \\
\textbf{FlashVID} & & 55.6 & 64.3 & \cellcolor{green!22}\textbf{52.9} & 49.4 & 54.5 & 62.1 & 55.5 & 56.9 & 89.2 \\
\textbf{UniComp} & & 54.7 & 62.4 & 51.8 & \cellcolor{green!22}\textbf{49.9} & 50.2 & 60.5 & 54.6 & 55.0 & 86.2 \\
\textbf{$C^2$ (Ours)} & & \cellcolor{green!22}\textbf{56.1} & \cellcolor{green!22}\textbf{66.4} & 52.1 & 49.8 & \cellcolor{green!22}\textbf{55.0} & \cellcolor{green!22}\textbf{63.0} & \cellcolor{green!22}\textbf{56.8} & \cellcolor{green!22}\textbf{57.7} & \cellcolor{green!22}\textbf{90.4} \\
\midrule
\textbf{FastVID} & \multirow[c]{5}{*}{2.5\%} & 50.6 & 56.8 & 47.6 & 47.4 & 50.9 & 55.6 & 53.1 & 52.5 & 82.3 \\
\textbf{HoliTom} & & 51.1 & 58.2 & 47.9 & 47.2 & 49.3 & 55.9 & 52.3 & 52.1 & 81.7 \\
\textbf{FlashVID} & & 52.7 & 59.8 & 50.4 & 48.0 & 52.4 & 58.1 & 53.8 & 54.2 & 85.0 \\
\textbf{UniComp} & & 50.3 & 54.8 & 47.8 & 48.4 & 47.8 & 54.8 & 51.7 & 51.1 & 80.1 \\
\textbf{$C^2$ (Ours)} & & \cellcolor{green!22}\textbf{55.4} & \cellcolor{green!22}\textbf{64.6} & \cellcolor{green!22}\textbf{52.0} & \cellcolor{green!22}\textbf{49.6} & \cellcolor{green!22}\textbf{53.2} & \cellcolor{green!22}\textbf{58.6} & \cellcolor{green!22}\textbf{54.1} & \cellcolor{green!22}\textbf{55.3} & \cellcolor{green!22}\textbf{86.7} \\
\bottomrule
\end{tabular}%
}
\caption{Video understanding results on Qwen3-VL across different
visual-token retention ratios. Rel. Acc. reports the average score
relative to the corresponding full-token model.
\protect\colorbox{green!22}{\textbf{Best}} denotes the best result within
each model and retention setting.}
\label{tab:qwen3_vl_video_benchmark}
\end{table*}
\begin{table*}[!t]
\centering
\renewcommand{\arraystretch}{0.80}
\resizebox{\textwidth}{!}{%
\begin{tabular}{lcccccccccc}
\toprule
\multirow[c]{2.5}{*}{\textbf{Method}} & \multirow[c]{1.5}{*}{\textbf{Retention}} & \multicolumn{4}{c}{\textbf{VideoMME}} & \multirow[c]{1.5}{*}{\textbf{LongVideo}} & \multirow[c]{2.5}{*}{\textbf{MVBench}} & \multirow[c]{2.5}{*}{\textbf{MLVU}} & \multicolumn{2}{c}{\textbf{Avg.}} \\
\cmidrule(lr){3-6} \cmidrule(lr){10-11}
& \textbf{Ratio} & \textbf{Overall} & \textbf{Short} & \textbf{Medium} & \textbf{Long} & \textbf{Bench} & & & \textbf{Score} & \textbf{Rel. Acc. (\%)} \\
\midrule
Vanilla & 100\% & {61.0} & {72.4} & {60.9} & {49.7} & {58.3} & {68.3} & {59.3} & {61.7} & {100} \\
\midrule 
FlashVID
& \multirow[c]{3}{*}{10\%}
& 54.7 & 65.0 & 52.8 & 46.2 & 56.6 & \cellcolor{green!22}\textbf{64.9} & 57.1 & 58.3 & 94.5 \\
$C^2$ (Ours) & & \cellcolor{green!22}\textbf{57.3} & \cellcolor{green!22}\textbf{68.7} & \cellcolor{green!22}\textbf{55.7} & \cellcolor{green!22}\textbf{47.7} & 56.9 & 64.5 & 57.1 & \cellcolor{green!22}\textbf{59.0} & \cellcolor{green!22}\textbf{95.5} \\
$C^2$ (Ours) + FastV
& & 56.6 & 67.3 & 55.2 & 47.1 & \cellcolor{green!22}\textbf{57.7} & 64.8 & \cellcolor{green!22}\textbf{57.9} & \cellcolor{green!22}\textbf{59.0} & \cellcolor{green!22}\textbf{95.5} \\
\midrule
FlashVID
& \multirow[c]{3}{*}{5\%}
& 52.4 & 61.3 & 50.0 & 45.9 & 55.0 & 63.2 & 54.6 & 56.3 & 91.2 \\
$C^2$ (Ours) & & \cellcolor{green!22}\textbf{55.2} & \cellcolor{green!22}\textbf{65.2} & \cellcolor{green!22}\textbf{53.1} & 47.3 & \cellcolor{green!22}\textbf{55.1} & 63.4 & \cellcolor{green!22}\textbf{55.3} & \cellcolor{green!22}\textbf{57.2} & \cellcolor{green!22}\textbf{92.8} \\
$C^2$ (Ours) + FastV
& & 55.0 & 64.7 & 52.1 & \cellcolor{green!22}\textbf{48.0} & 54.5 & \cellcolor{green!22}\textbf{63.5} & 54.7 & 56.9 & 92.2 \\
\bottomrule
\end{tabular}%
}
\caption{Compatibility of $C^2$ with inner-LLM token pruning on
Qwen2.5-VL. We apply FastV, an inner-LLM token-pruning method, on top of
$C^2$. Rel. Acc. reports the average score relative to the full-token
model. \protect\colorbox{green!22}{\textbf{Best}} denotes the best
result within each retention setting.}
\label{tab:fastv_compatibility}
\end{table*}

\subsection{Additional Comparison Methods on Qwen2.5-VL}
Table~\ref{tab:qwen25_vl_additional_benchmark} additionally compares
$C^2$ with STTM and LLaVA-Scissor on Qwen2.5-VL. At comparable
retention levels, $C^2$ consistently achieves higher average scores
than both methods, demonstrating a more favorable trade-off between
accuracy and compression.

\subsection{Additional Results on LLaVA-OneVision}
Table~\ref{tab:llava_ov_video_benchmark} reports the results with
LLaVA-OneVision across visual-token budgets. At 20\% retention, $C^2$
matches the full-token average score of 59.2. It retains 98.3\%, 94.6\%,
and 91.0\% relative accuracy at 10\%, 5\%, and 2.5\% retention,
respectively, demonstrating gradual degradation under increasingly
aggressive compression. $C^2$ also achieves the best average score at
every retention ratio, exceeding the strongest competing result by
0.1, 0.6, 0.4, and 0.3 points, respectively. These consistent results
indicate that the selected tokens preserve task-relevant evidence
across diverse video-understanding benchmarks.

\subsection{Additional Results on LLaVA-Video}
As shown in Table~\ref{tab:supp_llava_video_benchmark}, the same behavior is
observed with LLaVA-Video. $C^2$ obtains average scores of 61.6, 60.2,
58.4, and 56.6 at 20\%, 10\%, 5\%, and 2.5\% retention, preserving
98.6\%, 96.4\%, 93.5\%, and 90.6\% relative accuracy, respectively.
Its margin over the strongest baseline increases from 0.7 points at
20\% to 0.8, 1.6, and 2.0 points as the budget decreases. Moreover,
$C^2$ achieves the best result on every reported benchmark at 5\% and
2.5\% retention, showing that coverage-guided selection is particularly
effective in the low-token regime.

\subsection{Additional Results on Qwen3-VL}

For this evaluation, we use Qwen3-VL-8B which processes 32 uniformly sampled frames at
dynamic resolution. Its two-frame temporal patching yields up to
$(32/2)\times 2{,}048=32{,}768$ visual tokens per video. As shown in
Table~\ref{tab:qwen3_vl_video_benchmark}, $C^2$ achieves the highest
average score at every retention ratio, preserving 96.8\%, 93.3\%,
90.4\%, and 86.7\% relative accuracy at 20\%, 10\%, 5\%, and 2.5\%
retention, respectively. It exceeds the strongest competing result by
0.7, 0.1, 0.8, and 1.1 points and achieves the best score in every
benchmark column at 2.5\% retention. These results further demonstrate
that the effectiveness of $C^2$ generalizes across model families and
remains robust under highly constrained token budgets.

\subsection{Compatibility with Inner-LLM Token Pruning}
$C^2$ operates before the LLM and is compatible to inner-LLM
compression methods. We combine it with FastV using the FlashVID
configuration, which applies pruning at layer 20 with a 30\% inner-LLM
retention ratio. As shown in Table~\ref{tab:fastv_compatibility}, the
combined method preserves the $C^2$ average score of 59.0 at 10\%
retention. At 5\% retention, it obtains 56.9, only 0.3 points below
$C^2$ alone and 0.6 points above FlashVID. hese results demonstrate the compatibility of
$C^2$ with inner-LLM pruning .


\section{Limitations and Future Work}

\paragraph{Limitations}
$C^2$ forms temporal structures through transitive associations between
adjacent frames. Correspondence failures caused by abrupt motion,
temporary occlusion, or disappearance and reappearance can therefore
split the same content across multiple structures. In addition, $C^2$
performs query-agnostic selection based on video-level coverage and
diversity. Although this enables one-time compression reusable across
questions, it may underprioritize brief or subtle evidence relevant to
a particular query.

\paragraph{Future Work}
Future work will explore long-range or motion-aware correspondence to
reconnect disrupted structures, together with hierarchical filtering
and approximate or parallel selection to improve scalability. We also
plan to incorporate query relevance into GCS while retaining the
query-agnostic mode for reusable and multi-turn settings.
\section{More Visualizations}

\subsection{CAE Visualization}
Figure~\ref{fig:cae_visualizations} presents examples of the anchors
selected by CAE using Qwen2.5-VL at a 5\% visual-token retention ratio.
CAE distributes anchors according to residual feature-space coverage
rather than a fixed spatial density. When distinct contents are densely
grouped, a single anchor explains only part of their feature variation,
and the remaining large residuals trigger additional selections. The
highlighted boxes therefore retain multiple complementary tokens,
whereas homogeneous backgrounds receive fewer anchors because their
redundant tokens are explained early. This preserves fine-grained object
and attribute information while avoiding unnecessary tokens in
repetitive regions.

\subsection{CTM Visualization}
Figure~\ref{fig:ctm_visualization} presents an example of the
content-specific temporal structures constructed by CTM using
Qwen2.5-VL at a 5\% visual-token retention ratio. Shared segmentation
imposes common frame boundaries despite asynchronous content changes.
CTM instead connects corresponding anchors across adjacent frames while
separating unrelated contents, forming independent temporal structures
that preserve consistency without forcing all tokens to follow a single
video-level segmentation.

\subsection{Visualization of Failure Cases for $C^2$}
Although $C^2$ generally preserves task-relevant evidence under
aggressive compression, it can fail when critical content appears only
briefly, moves abruptly, or is occluded between adjacent frames. The
transition score may then fall below the CTM threshold and fragment the
same content into separate structures. Because GCS prioritizes high
accumulated coverage, such short fragments may be discarded despite
their relevance to the query. This failure mode particularly affects
momentary actions, transient objects, and reappearances after occlusion.
Figure~\ref{fig:failure_case_visualization} is reserved to illustrate
how this temporal discontinuity can remove decisive evidence while
preserving the broader video context.

\subsection{Qualitative Analysis}
Figure~\ref{fig:qualitative_visualizations} presents qualitative
comparisons with representative video-token compression methods using
Qwen2.5-VL at a 5\% visual-token retention ratio. $C^2$ preserves
decisive evidence for momentary actions, temporal counting, localized
attributes, and long-range event outcomes. These examples show that
coverage- and diversity-aware selection retains complementary spatial
and temporal evidence under aggressive compression.

\section{Usage of Large Language Models}
Large language models (LLMs) were used only to polish the manuscript
and did not contribute to research ideation, experimental design,
implementation, data analysis, result interpretation, or conclusions.
All substantive intellectual contributions were made by the authors.

\setcounter{dbltopnumber}{3}
\renewcommand{\dbltopfraction}{0.95}
\renewcommand{\dblfloatpagefraction}{0.55}
\def\suppRenderVisualizationFloats{}
\ifdefined\suppRenderVisualizationFloats
\ifdefined\suppVisualizationFloatsRendered
\else
\global\let\suppVisualizationFloatsRendered\relax

\begin{figure*}[t]
\centering
\begin{minipage}{\textwidth}
  \centering
  \includegraphics[width=0.96\textwidth]{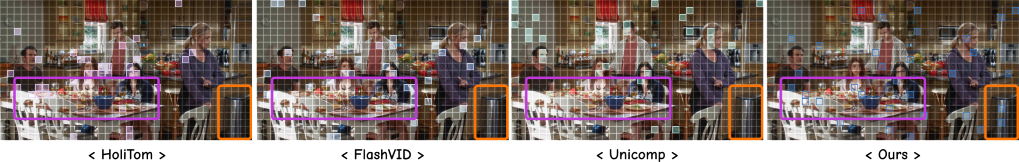}
  \par\smallskip
  \footnotesize\textbf{(a) CAE Example 1 with Qwen2.5-VL at a 5\%
  retention ratio.}
\end{minipage}

\medskip

\begin{minipage}{\textwidth}
  \centering
  \includegraphics[width=0.96\textwidth]{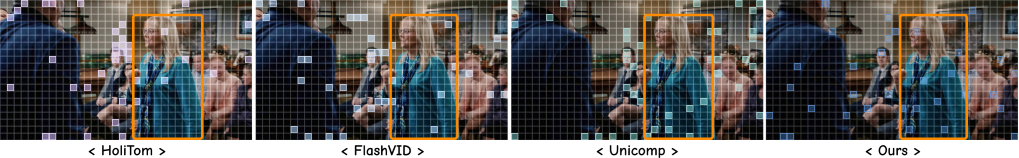}
  \par\smallskip
  \footnotesize\textbf{(b) CAE Example 2 with Qwen2.5-VL at a 5\%
  retention ratio.}
\end{minipage}

\caption{Qualitative visualization of CAE using Qwen2.5-VL at a 5\%
visual-token retention ratio. When multiple distinct contents are
grouped within the same bounding box, CAE retains multiple
complementary tokens instead of collapsing the region into a single
representative.}
\label{fig:cae_visualizations}
\end{figure*}

\begin{figure*}[t]
\centering
\includegraphics[width=0.96\textwidth]{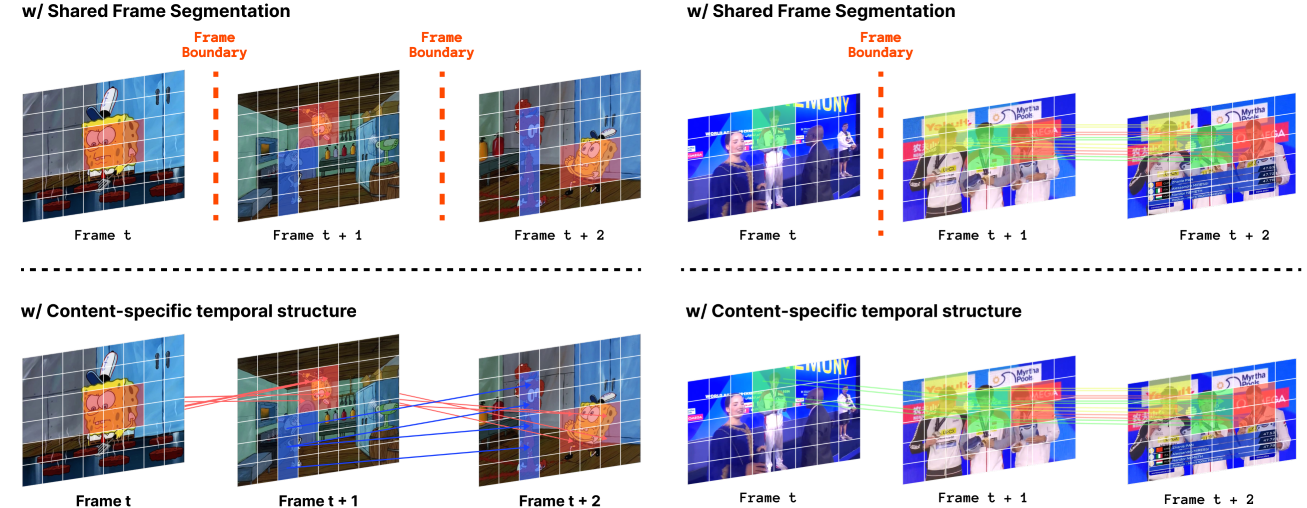}
\caption{Qualitative visualization of CTM using Qwen2.5-VL at a 5\%
visual-token retention ratio. Shared frame-level segmentation (top)
prevents associations from crossing common temporal boundaries, whereas
CTM (bottom) links corresponding anchors across adjacent frames and
allows each visual content to form an independent temporal structure.}
\label{fig:ctm_visualization}
\end{figure*}

\begin{figure*}[t]
\centering
\includegraphics[width=0.96\textwidth]{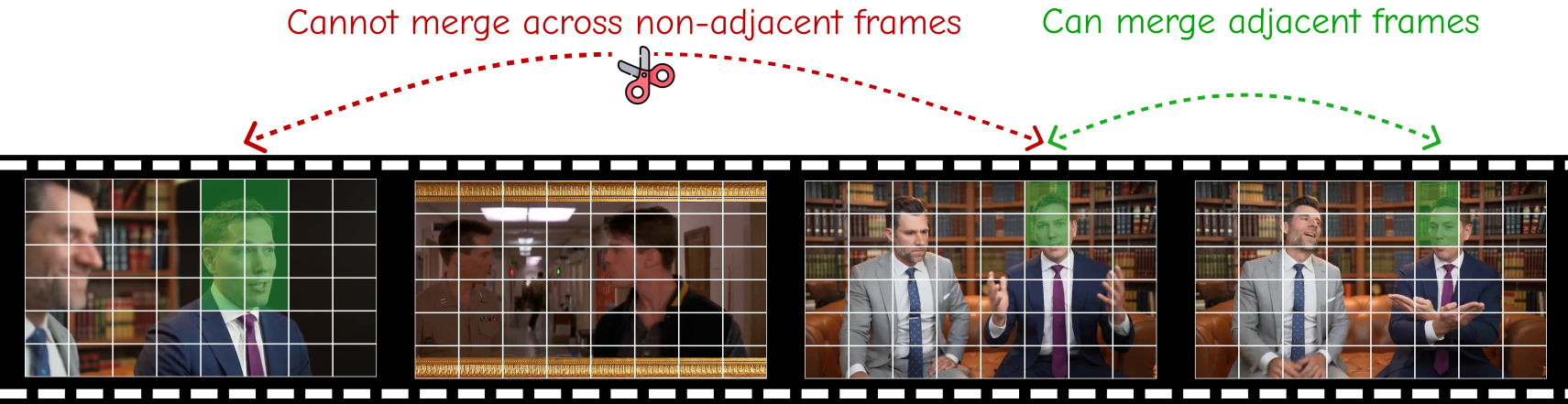}
\caption{Failure case caused by temporally discontinuous observations.
CTM can associate corresponding content across adjacent frames (green),
but cannot directly reconnect the same content after it disappears and
reappears in a non-adjacent frame (red), resulting in fragmented
temporal structures.}
\label{fig:failure_case_visualization}
\end{figure*}

\begin{figure*}[t]
\centering
\includegraphics[width=0.94\textwidth]{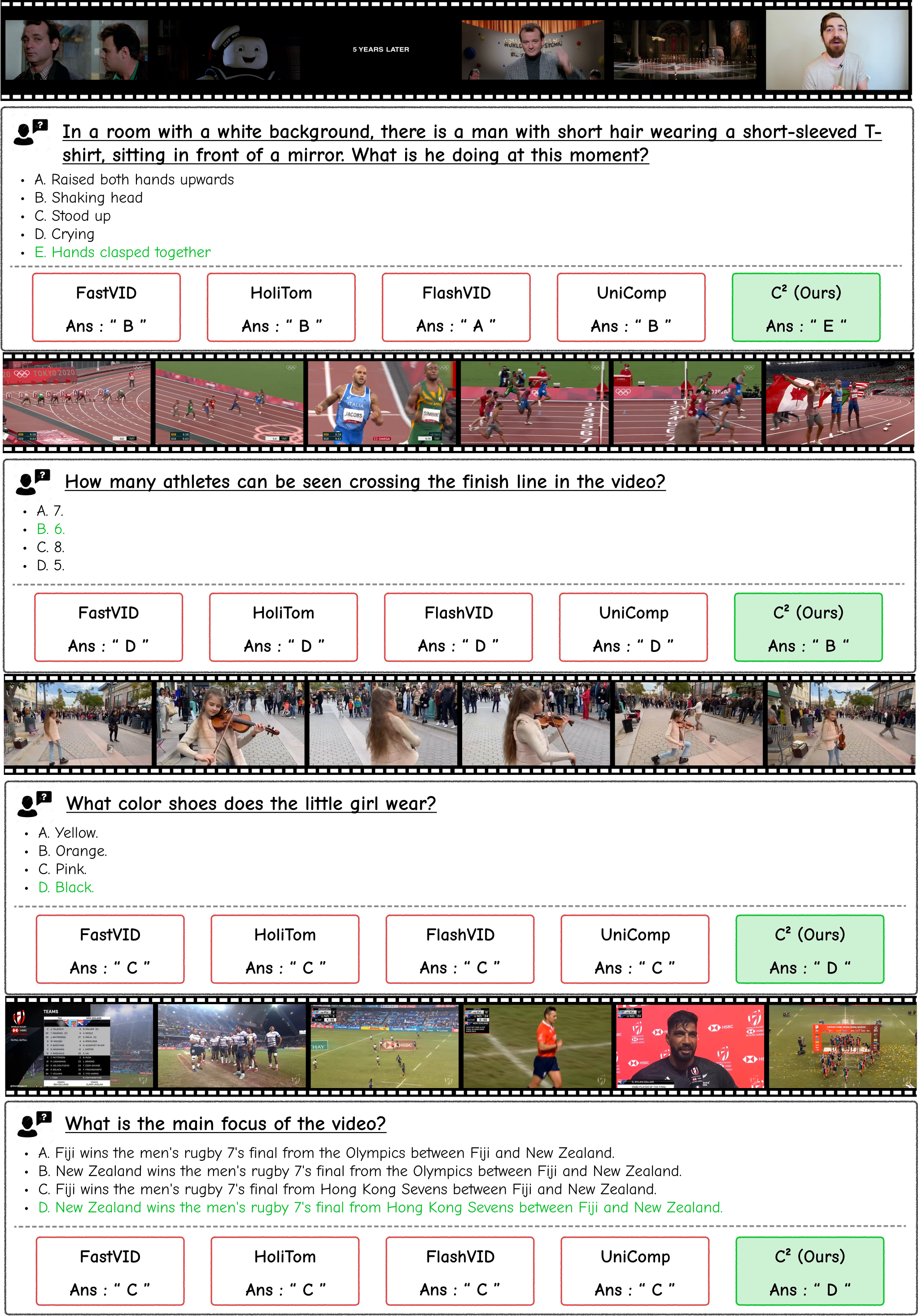}
\caption{Qualitative comparison with competing video-token compression
methods using Qwen2.5-VL at a 5\% visual-token retention ratio. The
examples cover momentary action recognition, temporal counting,
fine-grained attribute recognition, and holistic event understanding.
Correct and incorrect answers are highlighted in green and red,
respectively.}
\label{fig:qualitative_visualizations}
\end{figure*}

\fi
\fi
\FloatBarrier

\end{document}